\pdfoutput=1
\documentclass[10pt,twocolumn,letterpaper]{article}
\usepackage[T1]{fontenc}
\usepackage{mathptmx}
\usepackage[letterpaper,left=.78in,right=.78in,top=.78in,bottom=.83in,footskip=.40in]{geometry}
\usepackage{xspace,graphicx,booktabs,amssymb}
\usepackage[table,dvipsnames]{xcolor}

\usepackage{amsmath,amsfonts,bm}

\def\eqref#1{equation~\ref{#1}}

\def\1{\bm{1}}

\DeclareMathAlphabet{\mathsfit}{\encodingdefault}{\sfdefault}{m}{sl}
\SetMathAlphabet{\mathsfit}{bold}{\encodingdefault}{\sfdefault}{bx}{n}

\usepackage[font=small,labelsep=period]{caption}
\usepackage[shortlabels,inline]{enumitem}
\setlist[itemize]{noitemsep,leftmargin=*,topsep=2pt}
\usepackage{array,microtype}
\usepackage[numbers,sort&compress]{natbib}
\usepackage{tabularx,listings,float,etoolbox}
\usepackage[breakable]{tcolorbox}

\definecolor{linkblue}{HTML}{194F80}
\usepackage[breaklinks,colorlinks,allcolors=linkblue]{hyperref}
\usepackage[capitalize]{cleveref}
\crefname{section}{Sec.}{Secs.}
\Crefname{section}{Section}{Sections}
\crefname{appendix}{Appendix}{Appendices}
\crefname{table}{Table}{Tables}
\newcommand{\eg}{\emph{e.g.}\xspace}

\newcommand{\methodfull}{World-as-Prompt}
\newcommand{\method}{WAP\xspace}
\xspaceaddexceptions{\%}
\newcommand{\id}{\mathrm{ID}}
\newcommand{\ood}{\mathrm{OOD}}
\definecolor{oodred}{RGB}{190,25,25}
\definecolor{idgreen}{RGB}{0,110,55}
\DeclareRobustCommand{\oodtag}[1]{{\setlength{\fboxsep}{1pt}\colorbox{oodred!72}{\vphantom{Ag}\textcolor{white}{#1}}}}
\DeclareRobustCommand{\idtag}[1]{{\setlength{\fboxsep}{1pt}\colorbox{idgreen!72}{\vphantom{Ag}\textcolor{white}{#1}}}}

\title{World-as-Prompt: Rewriting Robot Observations\\for Robust Policy Execution}
\date{}
\newcommand{\ProjectPageURL}{https://embodiedcity.github.io/WAP/}
\newcommand{\DatasetURL}{https://huggingface.co/datasets/EmbodiedCity/WAP}
\newcommand{\CodeURL}{https://github.com/EmbodiedCity/WAP.code}
\newcommand{\ModelURL}{https://huggingface.co/EmbodiedCity/WAP}

\usepackage{fontawesome5}
\definecolor{wapResourceText}{HTML}{152867}
\definecolor{wapProjectIcon}{HTML}{D50079}
\definecolor{wapDatasetIcon}{HTML}{007E83}
\definecolor{wapModelIcon}{HTML}{BD6200}

\newcommand{\wapResource}[4]{%
  \ifdefempty{#1}
    {\mbox{\textcolor{#2}{#3}\,\textcolor{wapResourceText}{\textit{#4}}}}
    {\href{#1}{\mbox{\textcolor{#2}{#3}\,\textcolor{wapResourceText}{\textit{#4}}}}}}
\newcommand{\resourcebar}{%
  {\large
    \wapResource{\ProjectPageURL}{wapProjectIcon}{\faGlobeAmericas}{Project Page}%
    \hspace{2em}%
    \wapResource{\DatasetURL}{wapDatasetIcon}{\faDatabase}{Dataset}%
    \hspace{2em}%
    \wapResource{\CodeURL}{black}{\faGithub}{Code}%
    \hspace{2em}%
    \wapResource{\ModelURL}{wapModelIcon}{\faCube}{Model}}}

\newcommand{\wapAuthor}[3]{%
  \href{https://openreview.net/profile?id=\string~#1}{\textcolor{black}{#2}}%
  \textsuperscript{#3}}
\hypersetup{pdfauthor={Jianjie Fang, Ziyou Wang, Yichun Zheng, Zhaolu Wang, Rongze Tang, Jiacheng Xu, Xvyuan Liu, Chen Gao, Wei Wu, Xinlei Chen, Yong Li}}
\author{%
  \wapAuthor{Jianjie_Fang1}{Jianjie Fang}{1,\textdagger}\quad
  \wapAuthor{Ziyou_Wang3}{Ziyou Wang}{1,\textdagger}\quad
  \wapAuthor{Yichun_Zheng1}{Yichun Zheng}{2,\textdagger}\quad
  \wapAuthor{Zhaolu_Wang1}{Zhaolu Wang}{3}\quad
  \wapAuthor{Rongze_Tang1}{Rongze Tang}{3}\quad
  \wapAuthor{jiacheng_xu13}{Jiacheng Xu}{1}\\[2pt]
  \wapAuthor{Xvyuan_Liu1}{Xvyuan Liu}{1}\quad
  \wapAuthor{Chen_Gao3}{Chen Gao}{1,*}\quad
  \wapAuthor{Wei_Wu14}{Wei Wu}{4}\quad
  \wapAuthor{Xinlei_Chen3}{Xinlei Chen}{1,*}\quad
  \wapAuthor{Yong_Li7}{Yong Li}{1}\\[3pt]
  {\normalsize
    \textsuperscript{1}Tsinghua University\qquad
    \textsuperscript{2}Northeastern University\qquad
    \textsuperscript{3}Zhongguancun Academy\qquad \textsuperscript{4}Manifold AI}\\[2pt]
  {\small \textsuperscript{\textdagger}Equal contribution\qquad \textsuperscript{*}Corresponding authors\quad
  \href{mailto:chgao96@gmail.com}{\nolinkurl{chgao96@gmail.com}}\quad
  \href{mailto:chen.xinlei@sz.tsinghua.edu.cn}{\nolinkurl{chen.xinlei@sz.tsinghua.edu.cn}}}}

\hypersetup{pdftitle={World-as-Prompt: Rewriting Robot Observations for Robust Policy Execution}}
\makeatletter
\newcommand{\preprinttitle}{%
  {\LARGE\bfseries \@title\par}
  \vspace{.65em}
  {\large\begin{tabular}[t]{c}\@author\end{tabular}\par}
  \vspace{.65em}
  \resourcebar\par
  \vspace{.9em}}
\makeatother

\begin{document}
\twocolumn[{%
{\centering
    \preprinttitle
    \captionsetup{type=figure}%
    \includegraphics[width=\textwidth]{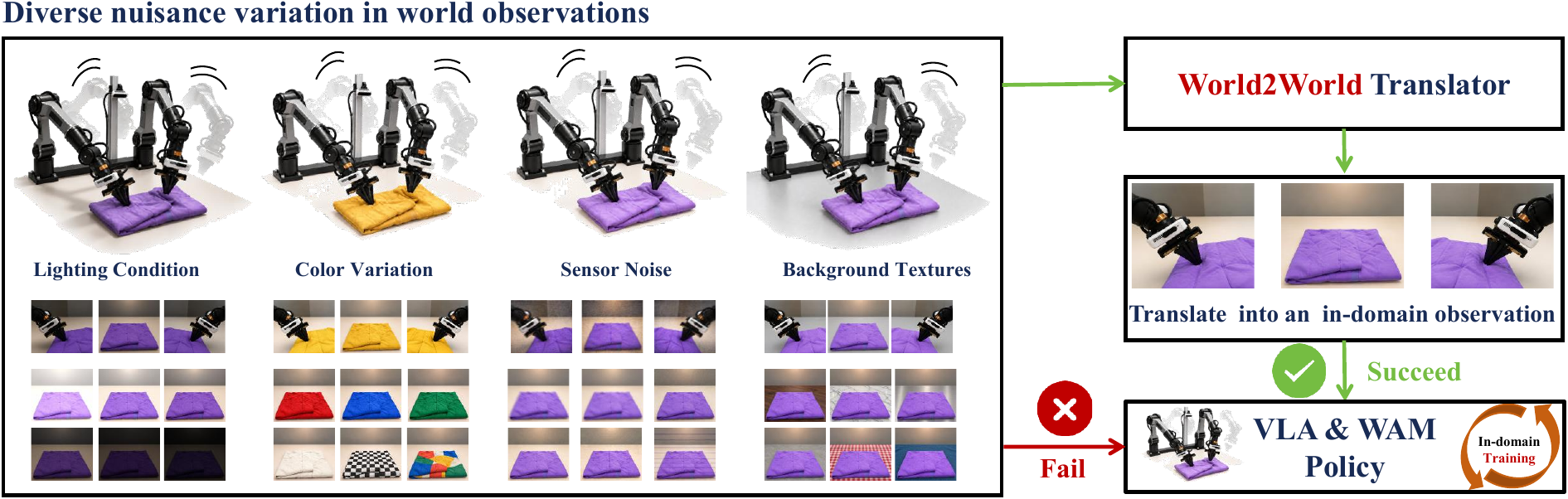}%
    \captionof{figure}{\textbf{\methodfull\ overview.}
    Using cloth folding as an example, the left panel is the out-of-distribution scene: lighting, object color, sensor noise, and background texture.
    The red path sends this shifted image to an in-domain-trained VLA or WAM and fails.
    The green path uses a world-to-world translator to rewrite it into an in-domain observation, and the same frozen policy succeeds on that RGB.}%
    \label{fig:pipeline}%
\par}
\vspace{8pt}
}]

\begin{abstract}
Vision-language-action and world-action policies learn useful manipulation from modest in-domain data, yet illumination, sensor noise, object color, and workspace texture turn the same task into an out-of-distribution (OOD) observation. Collecting action-labeled trajectories and retraining policies across visual conditions is time-consuming. Even a policy trained on variations in lighting, texture, and sensor noise may fail when these factors appear in new combinations. Agent or planner wrappers still leave the shifted observation in the control loop. We introduce \textbf{\methodfull~(\method)}, an observation-centric paradigm in which an in-domain reference image and structured appearance description serve as a prompt for the visual world the frozen policy expects. We instantiate this idea with a proof-of-concept world-to-world (W2W) translator that conditions on estimated depth of the OOD view, the reference, and the description to rewrite nuisance appearance toward the policy's training manifold without action labels or policy updates. We implement WAP with a pretrained 38B generator and evaluate it on RoboTwin2.0 Clean2Random, on held-out trajectories from LIBERO-Plus configurations used in translator training, and on a real robot folding cloth under unseen visual conditions. In closed-loop trials, WAP improves task success for every VLA and WAM tested with the translator, with gains ranging from 10.3 to 53.3 percentage points. Our error analysis identifies inaccurate depth estimates, distorted gripper--object contact geometry, and incomplete appearance translation as recurring sources of failure. The current translator adds 7--9 seconds per policy query. Because WAP operates on the RGB observations that robot policies already use, a single translator serves different VLA and WAM architectures without policy-specific fine-tuning or additional action-labeled demonstrations. Together, these experiments demonstrate the feasibility of WAP's central idea and highlight observation rewriting as a promising direction for future research on extending learned robot skills to new visual environments.

\end{abstract}

\section{Introduction}
\label{sec:intro}

After broad pretraining, vision-language-action models (VLAs) and world-action models (WAMs) have turned manipulation into a scalable learning problem. $\pi_0$ and $\pi_{0.5}$ pair a vision--language backbone with a flow-matching action expert and transfer that policy across robots and tasks~\citep{black2024pi0,pi05}; DM0 and its scaled successor DM0.5 push the same direction with an embodied-native corpus and a larger interaction dataset~\citep{dm02026,dm052026}. WAMs such as DreamZero, Fast-WAM, and X-WAM add video prediction to this stack~\citep{dreamzero2026,fastwam2026,xwam2026}. WorldScape Policy 2.0 conditions manipulation on a goal image or a demonstration video~\citep{su2026worldscapepolicy}, while MAWAM predicts the views of multiple robots together to coordinate their actions~\citep{tang2026mawam}. On a familiar camera and scene, these models can acquire useful behavior from a comparatively small task-specific dataset~\citep{kim2024openvla}.

That progress has a sharp boundary once the camera leaves the training appearance. Illumination, sensor noise, object color, and tabletop texture can turn the same task into an out-of-distribution (OOD) observation. Embodied scaling has not closed this gap. Deployment variants are difficult to demonstrate, and they compose too quickly to be covered by collecting more of the same trajectories: physical collection is slow, the visual factors multiply, and domain randomization covers only the shifts anticipated before training~\citep{tobin2017domain}. RoboTwin2.0 and LIBERO-Plus make the remaining drop explicit~\citep{chen2025robotwin,fei2026liberoplus}. The practical question is therefore how to present an unfamiliar view to a policy that is already competent in one visual domain.

An emerging response is to improve the \emph{system around} a capable frozen model. Modular WAM stacks isolate design choices that were previously entangled, while agentic robot harnesses combine planners, memory, analytic primitives, and frozen VLAs instead of repeatedly fine-tuning the low-level policy~\citep{openwam2026,zhang2026harnessvla}. Frozen world models can also guide action selection. Anchored Planning retrieves intermediate goal images from offline trajectories~\citep{liu2026anchored}, and CriticJEPA scores candidate actions by rolling them out in a frozen predictor~\citep{liu2026criticjepa}. A related pattern appears in language and image generation: prompt optimizers rewrite a user input into a form preferred by the downstream model and improve the final task or generation output~\citep{yang2024opro,hao2023promptist}. These systems suggest a broader principle: when the core model is competent but its interface is OOD, adapting the interface can be cheaper and more reusable than adapting the model.

The same pattern is emerging through alternative controllers: Code as Policies and CaP-X synthesize programs over control primitives~\citep{liang2023cap,fu2026capx}, HarnessVLA wraps a frozen VLA with a memory-guided agent~\citep{zhang2026harnessvla}, video generators propose visual futures for action decoders~\citep{seedance2026,liang2025videopolicy}, and VLMs such as GPT-6 Astra directly predict or correct actions~\citep{zhang2026astra,su2026astra}. Yet both policy retraining and these agentic wrappers remain \emph{policy-centric}: retraining couples visual adaptation to one checkpoint's weights and action demonstrations, while wrappers keep the shifted image in the loop or delegate control to another model.

We propose \textbf{\methodfull~(\method)} as an \emph{observation-centric} alternative: instead of adapting every policy to an unfamiliar world, we adapt the world observation back to the frozen policy. Unlike prior editing methods that map to a fixed canonical rendering requiring policy retraining~\citep{james2019rcan}, cross-paint the robot mask~\citep{chen2024mirage}, or strip background context~\citep{mirjalili2026arro}, \method treats each frozen policy's own training domain as a prompt specified by an in-domain reference and structured appearance text. We test this idea with an initial world-to-world (W2W) translator (\cref{fig:framework}) built on an inherited 38B generator, factoring geometry (depth) from target appearance (reference and text) without action labels or policy updates. The 38B checkpoint is a released feasibility vehicle, not a claim that this scale is necessary or optimal. Closed-loop execution serves as our functional test of actionable state retention, while \cref{sec:error-analysis} diagnoses where this depth-conditioned factorization breaks (\cref{fig:pipeline}).

We construct state-matched paired robot observations holding physical state fixed while varying appearance (depth of the current view, an in-domain reference, structured text, and target in-domain RGB). Trained solely on these visual pairs, one translator provides a policy-agnostic interface across distinct frozen VLAs and WAMs. We test paradigm feasibility on RoboTwin2.0, LIBERO-Plus, and real-robot cloth folding ($\pi_{0.5}$), where frozen policies recover across every perturbation; as an initial realization to verify viability rather than an optimized model, we evaluate one fixed 38B translator and identify latency, depth, and contact bottlenecks (\cref{sec:error-analysis}). Our contributions are threefold:
\begin{itemize}[leftmargin=*,topsep=0pt,itemsep=0pt,parsep=0pt,partopsep=0pt]
    \item We introduce \textbf{\methodfull}, which treats the appearance of a policy's training environment as a prompt for rewriting the observations it receives at deployment.
    \item We develop a \textbf{World2World} translator to realize this idea. It uses estimated depth to anchor the geometry of the current scene and renders that scene in the appearance specified by a reference image and a structured description.
    \item Using a single 38B generator, we demonstrate that observation rewriting improves closed-loop execution for frozen VLAs and WAMs. Across five policy--platform pairs, including real-robot cloth folding, overall OOD task success rises by 10.3--53.3 percentage points over raw observations.
\end{itemize}

\section{Related Work}
\label{sec:related}

\textbf{Policy-centric adaptation couples visual shifts to control.}
Domain randomization~\citep{tobin2017domain} and view augmentation~\citep{tian2024vista,chen2024roviaug} require action-supervised retraining over anticipated shifts. Geometry-aware and view-invariant policies modify the architecture or input representation via depth and multiview features~\citep{ze20243d,seo2023multi,abouzeid2025geoaware,wilcox2025adapt3r}. UniW(A)M learns to select an action interface for each chunk from a small set of target-task examples while keeping its backbone frozen~\citep{xu2026uniwam}. \method keeps both policy weights and native RGB inputs untouched, decoupling visual adaptation from control across frozen policies.

\textbf{Agentic wrappers keep shifted pixels in the loop.}
Language models, coding agents, and generative models compose programs, wrap frozen VLAs, or act as policies and correctors~\citep{ahn2022saycan,huang2022innermonologue,singh2023progprompt,liang2023cap,huang2023voxposer,huang2024rekep,fu2026capx,zhang2026harnessvla,seedance2026,liang2025videopolicy,zhang2026astra,su2026astra}. Embodied-R passes visual descriptions to a language model for spatial reasoning~\citep{zhao2025embodiedr}. In \method, the description guides an image edit before the frozen policy selects an action.

\textbf{Action-conditioned world models predict how a scene changes.}
Worldscape-MoE shares a video backbone across camera, robot-arm, and hand controls~\citep{fang2026worldscapemoe}. WorldVLN decodes predicted state transitions into waypoints for aerial navigation~\citep{zhao2026worldvln}. IMPACT weights regions associated with manipulated objects~\citep{tang2026impact}, and CAER compares predictions with and without action conditioning to identify which visual tokens to weight~\citep{fang2026caer}. To evaluate interactive world models, iWorld-Bench tests whether generated rollouts follow prescribed trajectories and retain information about earlier views~\citep{fang2026iworld}. For observation rewriting, the physical state is already given. The corresponding test is whether a frozen policy can still locate and manipulate the object after the current view has been translated.

\textbf{Observation editing targets fixed domains or masks.}
Prior translators typically suppress one factor, mask content, or require policy retraining~\citep{mirjalili2026arro,lepert2024shadow,isola2017pix2pix,zhu2017cyclegan,james2019rcan,chen2024mirage,coholich2026sim2real}: RCAN maps to one canonical rendering where policies are trained~\citep{james2019rcan}, Mirage and SHADOW cross-paint robot masks~\citep{chen2024mirage,lepert2024shadow}, and ARRO strips backgrounds~\citep{mirjalili2026arro}. Generic editors and world generators support editing or data synthesis~\citep{brooks2023instructpix2pix,zhang2023controlnet,wu2024videopretraining,bruce2024genie,li2026xiaomiroboticsu0}. Unlike viewpoint transfer or robustness changes inside a policy, \method maps shifted scenes back to an existing frozen policy's own training domain, specified via reference and structured text across lighting, texture, noise, color, and clutter.

\section{\methodfull}
\label{sec:method}

This section develops \method in three steps. We first define the task of
rewriting an OOD observation for a frozen policy (\cref{sec:formulation}).
We then collect state-matched observation pairs and process them into
annotated training data (\cref{sec:annotation}). Finally, we design the
World2World translator framework, covering its training, inference, and
interface to the downstream policy (\cref{sec:transfer}).

\subsection{Problem formulation}
\label{sec:formulation}

Let $\pi_\theta$ be a pretrained robot policy with frozen parameters $\theta$. At time $t$, it maps a set of RGB observations $x_t=\{x_t^v\}_{v=1}^{V}$, a language instruction $\ell$, and optional proprioception $q_t$ to an action or action chunk,
\begin{equation}
    a_t = \pi_\theta(x_t,\ell,q_t).
    \label{eq:policy}
\end{equation}
The policy is trained or fine-tuned on observations from an in-domain distribution
$p_{\id}(x\mid z,n_{\id})$, where $z$ denotes task-relevant physical state and
$n_{\id}$ denotes nuisance acquisition factors. At deployment, the same state
may be observed under $n_{\ood}$, yielding
$x_t^{\ood}\sim p_{\ood}(x\mid z_t,n_{\ood})$. Our setting assumes that the
task, embodiment, and action interface remain valid; the shift is primarily
visual. This is stricter than arbitrary domain transfer but covers common
changes in lighting, sensor response, object color, and workspace appearance.

\methodfull{} treats the target world as a prompt. We train a W2W translator
$F_\phi$ that rewrites the nuisance appearance of each observation into the
in-domain appearance and aims to preserve the task state seen by the policy:
\begin{equation}
 \begin{gathered}
 d_t=D\!\left(x_t^{\ood}\right),
 \qquad
 \hat{x}_t^{\id}
 =F_\phi\!\left(d_t,r^{\id},s^{\id}\right),\\
 a_t=\pi_\theta(\hat{x}_t^{\id},\ell,q_t),
 \end{gathered}
 \label{eq:wap}
\end{equation}
where $D$ is a frozen monocular depth estimator
(Depth Anything~3~\citep{lin2025depthanything3}), $r^{\id}$ is a reference
image from the desired domain, and $s^{\id}$ is a structured description of
that domain. The OOD image thus reaches $F_\phi$ only through its depth. Only
$\phi$ is learned; $D$ and $\theta$ stay fixed. We intentionally exclude the
source RGB in this proof-of-concept factorization so that target appearance is
governed strictly by the reference and text without leaking OOD textures, while
current geometry is carried by depth. This separation keeps the translation
target auditable, though it makes depth quality and symmetric-object
identifiability the primary bottlenecks examined later.

\subsection{Structured data collection and annotation}
\label{sec:annotation}

We design each training pair to separate appearance from task state. The
source and target observe the same simulator state, the source under an OOD
appearance and the target under the clean in-domain appearance, and the depth
$D$ estimates from the source view carries their shared geometry. The appearance
reference is a clean in-domain frame taken far from the target in time or
content, so it cannot serve as a shortcut to the target geometry. A structured
description of the target appearance completes the pair. It uses six
appearance fields: \emph{scene description}, \emph{workspace},
\emph{task objects}, \emph{irrelevant objects}, \emph{lighting}, and
\emph{background}. The manipulated-objects field (\emph{task\_objects} in
JSON) includes the robot and non-robot task entities. These fields contain
appearance only; positions, poses, contacts, and action progress are excluded.
When repeated task objects have similar shape, the prompt may include a short,
stable location anchor (\eg ``the red cup on the left'' or ``the blue cup near
the rear fixture'') to bind an appearance to the correct physical instance.
This is the only positional cue: exact coordinates and transient locations are
not encoded. Annotation warnings remain metadata, outside these six appearance
fields. An attribute named by the instruction (\eg ``the red cup'') is
treated as task-relevant identity and kept in the task-object description
rather than normalized as nuisance appearance. All pairs, drawn from RoboTwin and LIBERO
scenes, share this format (\cref{app:data}). Thus identity is supplied by the
reference and task-object text rather than inferred from depth alone. Stable
anchors help when repeated objects are visually similar; ambiguous multi-object
binding remains a possible failure mode. We therefore assume that task
identity is recoverable from depth, the static description, and its anchors:
when same-shaped objects whose color matters exchange positions or are
occluded, the anchors can become stale and the correct binding is not
identifiable from these inputs and are outside the evaluated scope. Flat depth-invisible cues, such as flush printed marks or screen indicators, likewise cannot be recovered from $d_t$ alone and are outside this factorization.

\begin{figure}[t]
    \centering
    \includegraphics[width=\linewidth]{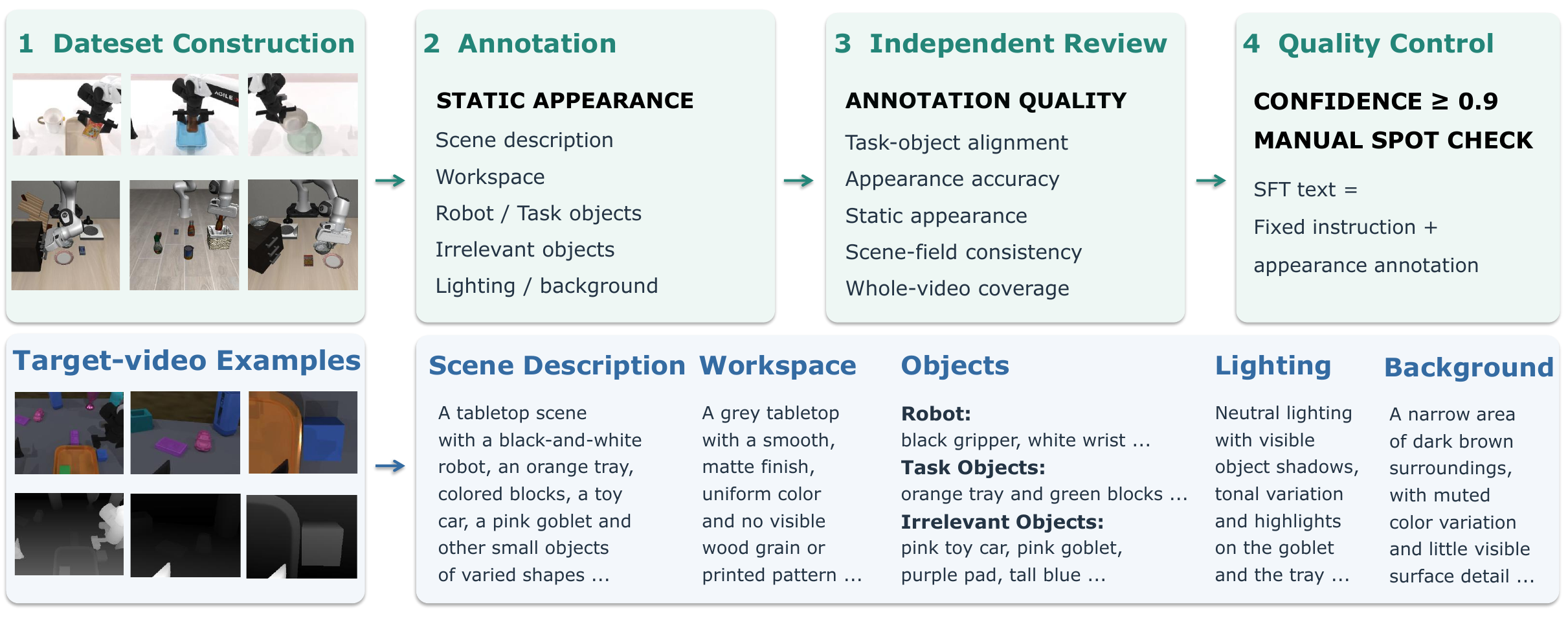}
    \caption{\textbf{Data pipeline and annotation example.}
    The pipeline has four parts: (1) dataset construction, (2) annotation,
    (3) independent review, and (4) quality control. We illustrate the structured prompt annotations using an example from the RoboTwin dataset.}
    \label{fig:annotation-review}
\end{figure}

\Cref{fig:annotation-review} shows the video-level annotation pipeline powered
by Qwen3.8-Flash~\citep{qwen2026qwen38next}. Generation and independent review
use the target video, task instruction, and task-object information;
annotations with confidence below 0.9 are discarded, and a retained subset is
manually spot-checked. The retained fields form the SFT text used with the
reference RGB and current depth, while the target RGB provides supervision.
Review findings and model reasoning remain metadata; the full protocol is given
in \cref{app:annotation}.

\subsection{World2World Translator framework}
\label{sec:transfer}

\begin{figure*}[t]
    \centering
    \includegraphics[width=\textwidth]{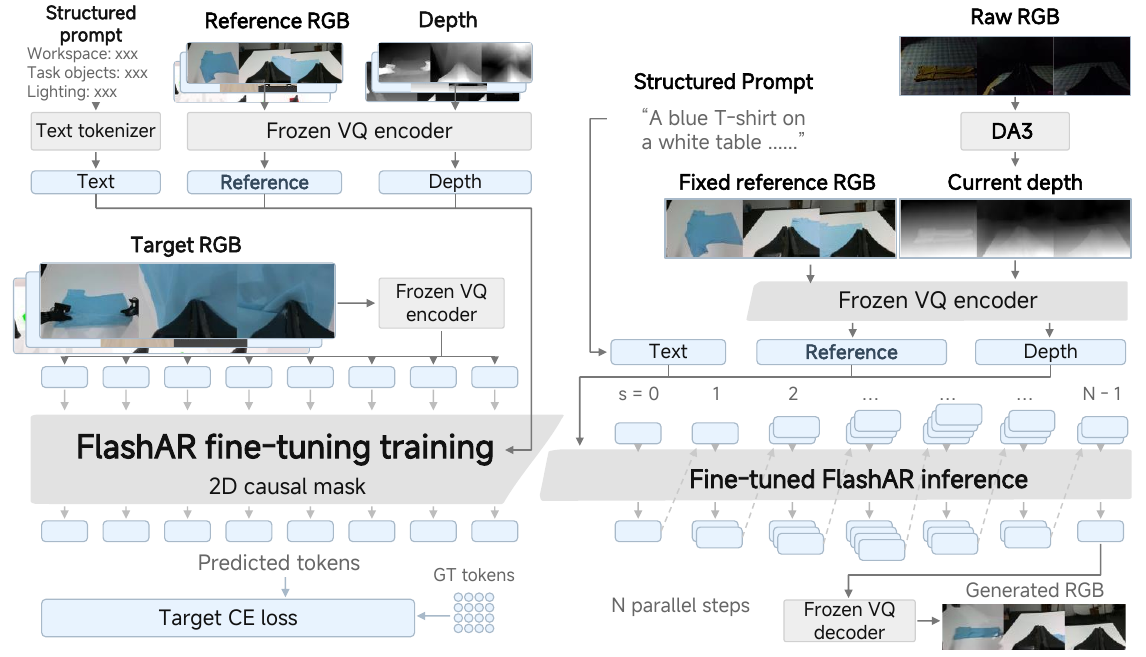}
    \caption{\textbf{World2World framework.}
    Left (training): the structured prompt, reference RGB, and depth condition
    the generator, which is fine-tuned with a cross-entropy loss on target RGB
    tokens.
    Right (inference): depth is estimated from the raw RGB and, with the prompt
    and a fixed reference, conditions the fine-tuned generator, which decodes
    $N$ sequential anti-diagonal steps with parallel tokens within each step; a
    frozen VQ decoder maps the generated tokens to RGB.}
    \label{fig:framework}
\end{figure*}

\Cref{fig:framework} shows the two stages of the translator. The generator
models discrete visual tokens autoregressively: a text tokenizer embeds the
structured prompt, and a frozen VQ encoder maps the reference RGB, the depth,
and the target RGB to token grids. Standard autoregressive decoding emits the
$h\times w$ target tokens one at a time in raster order, which is too slow for
a translator inside the control loop. We therefore fine-tune a FlashAR
generator~\citep{zhou2026flashar} in the multi-condition form of
\citet{li2026xiaomiroboticsu0}. This architecture and its decoding are
inherited as a high-capacity vehicle to test our formulation; our contribution
is the W2W task, its state-matched paired data and conditioning, and the
frozen-policy interface rather than a new generator architecture. We use zero-based
grid coordinates $(r,c)\in\{0,\ldots,h-1\}\times\{0,\ldots,w-1\}$. The target
token at $(r,c)$ belongs to the anti-diagonal step $s(r,c)=r+c$, and all tokens
of a step are predicted in parallel, so an image takes $N=h+w-1$ steps instead
of $hw$. The LIBERO canvas is $512\times256$ with a $32\times16$ token grid
($N=47$); RoboTwin2.0 and the real-robot canvas are $960\times240$ with a
$60\times15$ grid ($N=74$); the full configuration is in \cref{app:config}.

The three conditions in \cref{eq:wap} serve different roles. Depth is the
primary geometric cue for the current scene: viewpoint, shape, count, pose,
visibility, and contact. The reference provides high-bandwidth evidence about colors, textures,
and rendering characteristics that are cumbersome to enumerate. Structured
text, annotated with the six fields of \cref{sec:annotation}, makes the target
transformation explicit and auditable and carries what depth cannot express,
such as task-object identity.

Training uses the paired corpus of \cref{sec:annotation},
\begin{equation}
 \mathcal{D}_{\mathrm{tr}}
 =\{(d_i^{\mathrm{src}},r_i^{\id},s_i^{\id},y_i^{\id})\}_{i=1}^{K},
 \qquad
 d_i^{\mathrm{src}}=D\!\left(x_i^{\mathrm{src}}\right).
\end{equation}
For sample $i$, the condition tokens $\mathcal{C}_i$ (text, then reference,
then depth; \cref{app:assembly}) form a prefix with standard causal attention,
followed by the target tokens $u_{i,r,c}$ of $y_i^{\id}$ on the grid $\Omega$. Inside the target, a 2D causal mask lets the
token at $(r,c)$ attend to the whole prefix but only to target tokens of
earlier steps,
\begin{equation}
 M\big((r,c),(r',c')\big)=\mathbf{1}\!\left[s(r',c')<s(r,c)\right].
 \label{eq:step-mask}
\end{equation}
Tokens of the same step cannot see each other, which matches parallel
decoding and prevents leakage within a step. A horizontal and a vertical head
predict each target token, fused as
$z_{\mathrm{fuse}}=g_{r,c}\,z_{\mathrm{hor}}+(1-g_{r,c})\,z_{\mathrm{ver}}$,
where the scalar gate
$g_{r,c}=\sigma\big(\mathrm{MLP}([\mathbf{h}^{\mathrm{hor}}_{r,c-1};\mathbf{h}^{\mathrm{ver}}_{r-1,c}])\big)$
is computed from the hidden states of the left and upper neighbors; border
positions use the single available head~\citep{zhou2026flashar,li2026xiaomiroboticsu0}.
Training minimizes the cross-entropy of this fused prediction on target tokens
only,
\begin{equation}
 \mathcal{L}_{\mathrm{tr}}(\phi)
 =-\sum_{i=1}^{K}\sum_{(r,c)\in\Omega}
 \log p_\phi\!\left(u_{i,r,c}\mid \mathcal{C}_i,\,u_{i,<s(r,c)}\right),
 \label{eq:transfer-loss}
\end{equation}
where $p_\phi=\mathrm{softmax}(z_{\mathrm{fuse}})$ and $u_{i,<s}$ denotes the
target tokens of steps before $s$.
The prefix, including the reference, is
context and never a generation target, and no actions or rewards enter the
objective. The objective has no separate geometric or contact term; state
preservation comes from the depth condition and from pairs that share one
state. The SFT format, prompt, and configuration are given in \cref{app:assembly}.

At inference, $D$ converts the raw OOD RGB into the depth condition $d_t$,
and the structured prompt and a fixed reference complete the prefix. The
generator decodes the target in $N$ sequential steps, each predicting its
tokens in parallel, and a frozen VQ decoder
returns the RGB image passed to the policy. Deployment needs only the
in-domain side of the prompt: a reference frame from a disjoint in-domain
rollout of the same task, recorded before evaluation, and a description of that
domain in the six-field format of \cref{sec:annotation}. Both are prepared once per task from
in-domain data, the OOD scene is never annotated, and one reference and
description serve the whole episode.

For $V>1$, the views are tiled in a fixed order into one canvas, so the depth
and the reference each form a single grid, and one request generates an RGB
grid with the same layout under the shared appearance description. The
generated grid is split back into views under their original names and order,
so the downstream policy receives exactly the tensor layout used in training.

\method is inserted in front of the policy's observation preprocessing. At
each query, camera frames are translated, resized by the policy's own
preprocessing, and written back to their original keys; language,
proprioception, action normalization, and policy state pass through unchanged.
For image-history policies, each newly appended frame is translated. Because
each query waits for translation, its latency adds directly to execution time
(\cref{app:runtime-efficiency}).

Here, \emph{zero-shot} means deployment after translator training without new
action labels, policy fine-tuning, or architecture changes; it does not imply
unseen target-domain observations or new task competence. An empty
irrelevant-object field prompts removal of irrelevant objects
(\cref{appv15:full-runtime}).

\section{Experiments}
\label{sec:experiments}

\begin{figure*}[t]
    \centering
    \includegraphics[width=\textwidth]{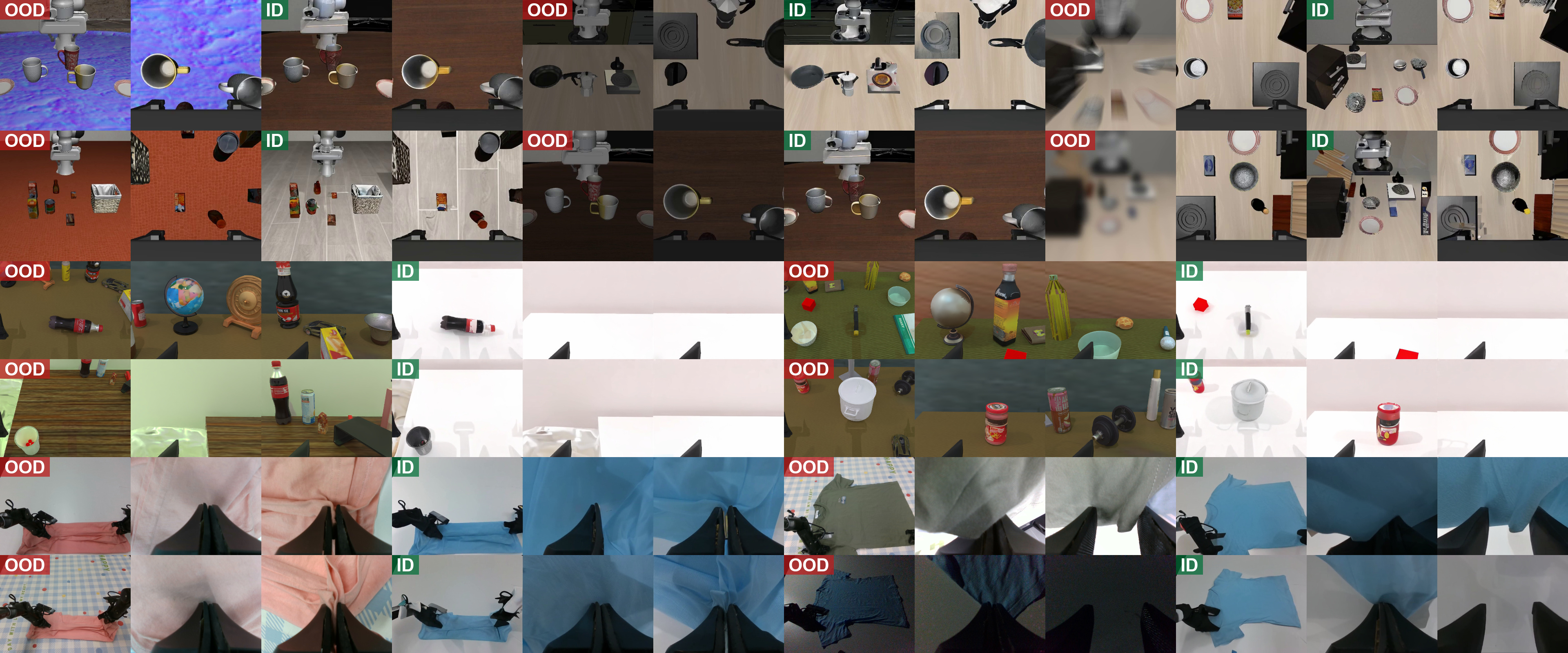}
    \caption{\textbf{World2World translation examples.}
    In each pair, the \oodtag{OOD observation} (left) is translated into the \idtag{in-domain observation} (right).
    Rows 1--2: LIBERO-Plus background, lighting, and noise shifts (agent and wrist views); rows 3--4: RoboTwin2.0 randomized scenes (head and two wrist cameras); rows 5--6: real-robot cloth folding under different illumination, cloth colors, and tabletop backgrounds (top and two arm cameras).}
    \label{fig:case-show}
\end{figure*}

\subsection{Experimental setup}
\label{sec:eval-protocol}

\textbf{Benchmarks and policies.}
We evaluate one fixed 38B proof-of-concept translator---fine-tuned on
$27{,}510$ RoboTwin and $485{,}267$ LIBERO state-matched pairs
(\cref{app:data})---across three manipulation platforms:
(i) RoboTwin2.0 Clean2Random~\citep{chen2025robotwin} with
$\pi_{0.5}$~\citep{pi05} and X-WAM~\citep{xwam2026} under the clean-only
co-training protocol (50 clean demonstrations per task across 50 tasks) and 100
evaluation episodes per task in Clean and Randomized scenes mixing clutter,
background texture, lighting, and physical variation;
(ii) LIBERO-Plus~\citep{liu2023libero,fei2026liberoplus} with
$\pi_0$~\citep{black2024pi0} and Fast-WAM~\citep{fastwam2026} across $1{,}142$
Light, $1{,}076$ Background, and $1{,}601$ Noise episodes per policy; and
(iii) real-robot cloth folding on a Piper arm with a $\pi_{0.5}$~\citep{pi05}
checkpoint post-trained on 511 in-domain episodes (\cref{app:real-pi05}), taking three
$224\times224$ RGB views and a 14-dimensional joint-angle state to predict
50-step chunks of 14-dimensional joint-angle actions across held-out
cloth-color, tabletop, and illumination shifts.
Simulation benchmarks also compare against additional unwrapped reference policies
(\cref{tab:robotwin-c2r,tab:libero-plus}). All policies remain frozen under
\method, and all evaluation trajectories are held out from translator training
(\cref{app:data,app:baseline-sources}). The split is made before frame sampling;
LIBERO-Plus is transductive at the task/configuration level, whereas evaluation
trajectories never enter SFT. The paired visual corpus contains no action or
proprioceptive labels.

\textbf{Protocol and metrics.}
We evaluate WAP by comparing the closed-loop task success of the same frozen policy with raw and WAP-translated observations.
For every policy paired with \method, we run identical task configurations,
initial resets, and evaluation seeds on raw observations and with the \method
front-end under one fixed inference setup, isolating the effect of observation
rewriting. Clean (RoboTwin), Original (LIBERO-Plus), and all per-factor scores
in \cref{tab:robotwin-c2r,tab:libero-plus} are locally remeasured on our
machines rather than copied from heterogeneous reports.
Real-robot evaluation runs ten trials per condition and method under matched
language instructions, workspace geometry, initial-state distributions, and
terminal-fold criteria, sharing identical cloth and tabletop replacements.

We report success rates (\%) and percentage-point changes; LIBERO-Plus Avg.\
is the unweighted mean over Light, Background, and Noise, and real-robot
Overall OOD pools all 30 shifted trials. Simulation entries average three independent runs.

On LIBERO-Plus, failure rescue is the fraction of raw-policy failures that succeed with \method. Success retention is the fraction of raw-policy successes that still succeed with \method. We compare episode times on trials that succeed in both runs. See Appendix~\ref{app:libero} for further details on the experimental setup.

\subsection{Visualizing World2World translation}
\label{sec:w2w-visual}

\Cref{fig:case-show} illustrates translations passed to the frozen policies:
nuisance textures, illumination shifts, and sensor corruptions are mapped back
toward the policy's training appearance while robot poses, object layout, and
cloth configuration remain clearly preserved across LIBERO-Plus, RoboTwin2.0,
and the physical Piper workspace. At each query, synchronized views are tiled in
the fixed training order, translated in one request, and split back to their
original camera keys without changing policy input dimensions or camera
calibration; remaining failure modes are examined in
\cref{sec:error-analysis}.

\begin{table*}[t]
    \definecolor{tableloss}{RGB}{164,70,61}
    \definecolor{tablegain}{RGB}{36,108,77}
    \newcommand{\dropcell}[3]{\cellcolor{tableloss!#3}#1%
        \textsuperscript{\tiny\textcolor{tableloss}{$\downarrow$#2}}}
    \newcommand{\gaincell}[2]{\textbf{#1}%
        \textsuperscript{\tiny\textcolor{tablegain}{$\uparrow$#2}}}
    \centering
    \begin{minipage}[t]{0.39\linewidth}
        \vspace{0pt}
        \caption{\raggedright\textbf{RoboTwin2.0 Clean2Random.}
        Success rates (\%); Clean and factor scores are locally remeasured.
        Randomized mixes visual and physical changes; \method reports
        Randomized only.}
        \label{tab:robotwin-c2r}
        \fontsize{7.5}{9}\selectfont
        \setlength{\tabcolsep}{2pt}
        \renewcommand{\arraystretch}{1.06}
        \begin{tabular*}{\linewidth}{@{\extracolsep{\fill}}lrrr@{}}
        \toprule
        \textbf{Policy} & \textbf{Clean} & \shortstack{\textbf{Random-}\\\textbf{ized}} & \textbf{Avg.} \\
        \midrule
        \multicolumn{4}{c}{\textit{Unwrapped reference policies}} \\
        \midrule
        X-VLA~\citep{zheng2026x} & 66.5 & \dropcell{22.2}{44.3}{22} & 44.4 \\
        ABot-M0~\citep{yang2026abot} & 57.6 & \dropcell{30.3}{27.3}{15} & 44.0 \\
        \midrule
        \multicolumn{4}{c}{\textit{Unwrapped reference policies}} \\
        \midrule
        Fast-WAM~\citep{fastwam2026} & 78.8 & \dropcell{2.1}{76.7}{28} & 40.5 \\
        OpenWAM-$\alpha$~\citep{openwam2026} & 87.9 & \dropcell{48.4}{39.5}{20} & 68.2 \\
        \midrule
        \multicolumn{4}{c}{\textit{Reference and WAP results}} \\
        \midrule
        $\pi_{0.5}$~\citep{pi05} (raw) & 70.7 & \dropcell{46.0}{24.7}{14} & 58.4 \\
        \rowcolor{tablegain!9}
        $\pi_{0.5}$ + \textcolor{tablegain}{\method} & -- & \gaincell{59.1}{\textcolor{tablegain}{13.1}} & -- \\
        X-WAM~\citep{xwam2026} (raw) & 70.0 & \dropcell{25.8}{44.2}{22} & 47.9 \\
        \rowcolor{tablegain!9}
        X-WAM + \textcolor{tablegain}{\method} & -- & \gaincell{56.6}{\textcolor{tablegain}{30.8}} & -- \\
        \bottomrule
        \end{tabular*}
    \end{minipage}\hfill
    \begin{minipage}[t]{0.58\linewidth}
        \vspace{0pt}
        \caption{\raggedright\textbf{LIBERO-Plus evaluation under visual perturbations.}
        Success rates (\%) and three-factor mean (Avg.). Original and factor
        scores are locally remeasured. The translator uses LIBERO-Plus task
        configurations (transductive adaptation); evaluation trajectories are
        held out.}
        \label{tab:libero-plus}
        \fontsize{7.5}{9}\selectfont
        \setlength{\tabcolsep}{2pt}
        \renewcommand{\arraystretch}{1.06}
        \begin{tabular*}{\linewidth}{@{\extracolsep{\fill}}lrrrrr@{}}
        \toprule
        \textbf{Policy} & \textbf{Original} & \textbf{Light} &
        \shortstack{\textbf{Back-}\\\textbf{ground}} & \textbf{Noise} & \textbf{Avg.} \\
        \midrule
        \multicolumn{6}{c}{\textit{Unwrapped reference policies}} \\
        \midrule
        OpenVLA-OFT~\citep{kim2025fine} & 96.9 & \dropcell{91.1}{5.8}{7} & \dropcell{94.9}{2.0}{5} & \dropcell{73.8}{23.1}{14} & \dropcell{86.6}{10.3}{9} \\
        StarVLA~\citep{community2026starvla} & 98.1 & \dropcell{94.9}{3.2}{6} & \dropcell{95.0}{3.1}{6} & \dropcell{77.2}{20.9}{13} & \dropcell{89.0}{9.1}{8} \\
        ABot-M0~\citep{yang2026abot} & 98.2 & \dropcell{96.0}{2.2}{5} & \dropcell{92.4}{5.8}{7} & \dropcell{87.2}{11.0}{9} & \dropcell{91.9}{6.3}{7} \\
        \midrule
        \multicolumn{6}{c}{\textit{Unwrapped reference policies}} \\
        \midrule
        OpenWAM-$\alpha$~\citep{openwam2026} & 99.0 & \dropcell{97.3}{1.7}{5} & \dropcell{85.9}{13.1}{10} & \dropcell{38.8}{60.2}{28} & \dropcell{74.0}{25.0}{14} \\
        \midrule
        \multicolumn{6}{c}{\textit{Our evaluation}} \\
        \midrule
        $\pi_0$~\citep{black2024pi0} (raw) & 94.2 & \dropcell{87.0}{7.2}{7} & \dropcell{80.7}{13.5}{10} & \dropcell{80.0}{14.2}{10} & \dropcell{82.6}{11.6}{9} \\
        \rowcolor{tablegain!9}
        $\pi_0$ + \textcolor{tablegain}{\method} & -- & \gaincell{94.8}{7.8} & \gaincell{93.6}{12.9} & \gaincell{90.3}{10.3} & \gaincell{92.9}{10.3} \\
        \addlinespace[2pt]
        Fast-WAM~\citep{fastwam2026} (raw) & 97.6 & \dropcell{92.4}{5.2}{7} & \dropcell{58.8}{38.8}{20} & \dropcell{63.0}{34.6}{18} & \dropcell{71.4}{26.2}{15} \\
        \rowcolor{tablegain!9}
        Fast-WAM + \textcolor{tablegain}{\method} & -- & \gaincell{98.7}{6.3} & \gaincell{92.1}{33.3} & \gaincell{87.9}{24.9} & \gaincell{92.9}{21.5} \\
        \bottomrule
        \end{tabular*}
    \end{minipage}

    \vspace{4pt}
    \fontsize{7.5}{8.5}\selectfont
    \setlength{\tabcolsep}{6pt}
    \renewcommand{\arraystretch}{1.0}
    \caption{\textbf{Real-robot cloth-folding success rates (\%).}
    Each condition uses ten trials; Overall OOD pools the 30 shifted trials
    (95\% Wilson intervals: 10--37 raw, 56--86 with \method).}
    \label{tab:real-robot}
    \begin{tabular*}{\textwidth}{@{\extracolsep{\fill}}lccccc@{}}
        \toprule
        \textbf{Method} & \textbf{ID} & \textbf{Cloth color} &
        \textbf{Tabletop} & \textbf{Illumination} & \textbf{Overall OOD} \\
        \midrule
        $\pi_{0.5}$~\citep{pi05} & 100.0 & \dropcell{40.0}{60.0}{28} & \dropcell{0.0}{100.0}{28} & \dropcell{20.0}{80.0}{28} & \dropcell{20.0}{80.0}{28} \\
        \rowcolor{tablegain!9}
        $\pi_{0.5}$ + \textcolor{tablegain}{\method} & 100.0 & \gaincell{100.0}{60.0} & \gaincell{60.0}{60.0} & \gaincell{60.0}{40.0} & \gaincell{73.3}{53.3} \\
        \bottomrule
    \end{tabular*}
\end{table*}

\subsection{Closed-loop results}
\label{sec:results}

\method improves closed-loop success across all evaluated policies and visual
perturbations without updating policy weights; green rows and upward
superscripts denote paired gains over locally remeasured raw runs.
\textbf{RoboTwin2.0.} Randomized success rises to $59.1\%$ for $\pi_{0.5}$
($+13.1$) and $56.6\%$ for X-WAM ($+30.8$; \cref{tab:robotwin-c2r}). Both
checkpoints achieve comparable Clean accuracy ($70.7\%$ vs.\ $70.0\%$), yet
X-WAM degrades much further under randomization ($25.8\%$ vs.\ $46.0\%$), so
its larger recovery with \method reflects greater shift sensitivity rather than
weaker clean competence. Because Randomized couples visual and physical
perturbations, isolated visual factors are evaluated next on LIBERO-Plus.

\textbf{LIBERO-Plus.} Mean success across Light, Background, and Noise rises
from $82.6\%$ to $92.9\%$ for $\pi_0$ (paired 95\% CI $[9.3, 11.4]$) and from
$71.4\%$ to $92.9\%$ for Fast-WAM ($[20.1, 22.9]$), with every per-factor
interval excluding zero (\cref{tab:libero-plus,tab:libero-outcomes}). Fast-WAM
starts from a higher Original score ($97.6\%$ vs.\ $94.2\%$) yet drops sharply
under Background and Noise, where \method brings $+33.3$ and $+24.9$ points,
showing that strong in-domain competence can coexist with appearance fragility.
This difference aligns with visual representations: $\pi_0$ builds on semantic
VLM features~\citep{black2024pi0}, whereas Fast-WAM and X-WAM encode frames via
video-pretrained VAEs~\citep{fastwam2026,xwam2026} whose reconstruction-oriented
latents retain texture and lighting details sensitive to domain
shift~\citep{yan2026robustwam}. This is a mechanistic interpretation rather
than a controlled comparison of representation families. Clean-scene reruns on
shared failures support this interpretation, rescuing $75.9$--$95.3\%$ of persistent Fast-WAM failures
versus $26.1$--$48.6\%$ for $\pi_0$ (\cref{app:libero-diagnostics}); this
reflects checkpoint representation sensitivity rather than a general ranking of
VLA versus WAM architectures.

\textbf{Real robot.} Physical OOD success increases from $6/30$ to $22/30$
($20.0\%$ to $73.3\%$; \cref{tab:real-robot}), with $+60.0$-point gains under
cloth-color and tabletop changes and $+40.0$ points under illumination, while
both methods succeed in all ten ID trials. Extending simulated visual shifts to
deformable manipulation, all real-world OOD conditions are zero-shot:
translator SFT uses simulator data only and $\pi_{0.5}$ post-training sees only
in-domain appearance.

\subsection{Learned image-to-image baseline}
\label{sec:i2i-baseline}

We train the 1.6B SANA-Sprint model~\citep{chen2025sanasprint} to generate
in-domain RGB directly from OOD RGB and the structured description, using
the same training data and number of steps as \method. We evaluate both
translators with the same frozen policies on the full LIBERO-Plus evaluation
episodes (\cref{tab:i2i-baseline}). Across Light, Background, and Noise,
SANA-Sprint achieves mean success rates of 73.4\% for $\pi_0$ and 62.4\%
for Fast-WAM, compared with 82.6\% and 71.4\% on raw observations and
92.9\% for both policies with \method. Fast-WAM under Background is the
only case in which SANA-Sprint improves on raw observations, from 58.8\%
to 70.4\%. \method reaches 92.1\% on the same episodes. We next examine how
the choice of conditioning inputs affects translation within \method.

\begin{table}[htbp]
  \caption{\textbf{Learned image-to-image baseline on LIBERO-Plus.} Success
  rates (\%) on the episodes of \cref{tab:libero-plus}.}
  \label{tab:i2i-baseline}
  \centering
  \footnotesize
  \setlength{\tabcolsep}{3pt}
  \begin{tabular*}{\linewidth}{@{\extracolsep{\fill}}lrrrr@{}}
    \toprule
    & Light & Background & Noise & Mean \\
    \midrule
    $\pi_0$ (raw) & 87.0 & 80.7 & 80.0 & 82.6 \\
    $\pi_0$ + SANA-Sprint & 78.1 & 68.7 & 73.3 & 73.4 \\
    $\pi_0$ + \method & 94.8 & 93.6 & 90.3 & 92.9 \\
    \midrule
    Fast-WAM (raw) & 92.4 & 58.8 & 63.0 & 71.4 \\
    Fast-WAM + SANA-Sprint & 68.4 & 70.4 & 48.3 & 62.4 \\
    Fast-WAM + \method & 98.7 & 92.1 & 87.9 & 92.9 \\
    \bottomrule
  \end{tabular*}
\end{table}

\subsection{Traditional baselines and \method ablations}
\label{sec:ablations}

\begin{table}[!t]
    \centering
    \scriptsize
    \setlength{\tabcolsep}{2.5pt}
    \renewcommand{\arraystretch}{1.02}
    \caption{\textbf{Matched traditional baselines and \method ablations on LIBERO-Plus.}
    Success rates (\%) on 120 matched episodes per factor with frozen
    $\pi_0$ and Fast-WAM. Every ablation translator is trained for the same
    number of steps as the full model in \cref{tab:libero-plus}.}
    \label{tab:ablation-full}
    \begin{tabular*}{\linewidth}{@{\extracolsep{\fill}}llcc@{}}
        \toprule
        \textbf{Category} & \textbf{Shift / scope} & $\pi_0$~\citep{black2024pi0} & \textbf{Fast-WAM}~\citep{fastwam2026} \\
        \midrule
        \multicolumn{4}{c}{\textit{Traditional baselines}} \\
        \midrule
        CLAHE~\citep{zuiderveld1994clahe} & Light & 90.8 & 80.0 \\
        NLM~\citep{buades2005nlm} & Noise & 71.7 & 40.0 \\
        Histogram matching~\citep{gonzalez2018dip} & Light & 85.8 & 75.0 \\
        Histogram matching~\citep{gonzalez2018dip} & Background & 66.7 & 30.8 \\
        \midrule
        \multicolumn{4}{c}{\textit{WAP ablations}} \\
        \midrule
        Text+Ref+RGB+Depth & Background & 85.0 & 85.0 \\
        Text+Ref+RGB+Depth & Light & 87.5 & 82.5 \\
        Text+Ref+RGB+Depth & Noise & 85.0 & 65.0 \\
        Text+Ref+RGB+Depth & Three-factor mean & 85.8 & 77.5 \\
        \addlinespace[1.5pt]
        Text+Depth & Background & 90.0 & 85.0 \\
        Text+Depth & Light & 89.2 & 85.0 \\
        Text+Depth & Noise & 88.1 & 65.0 \\
        Text+Depth & Three-factor mean & 89.1 & 78.3 \\
        \addlinespace[1.5pt]
        Reference+Depth & Background & 78.5 & 65.0 \\
        Reference+Depth & Light & 80.5 & 67.5 \\
        Reference+Depth & Noise & 79.6 & 50.0 \\
        Reference+Depth & Three-factor mean & 79.5 & 60.8 \\
        \addlinespace[1.5pt]
        Depth only & Background & 65.0 & 50.0 \\
        Depth only & Light & 62.5 & 50.0 \\
        Depth only & Noise & 67.5 & 42.5 \\
        Depth only & Three-factor mean & 65.0 & 47.5 \\
        \bottomrule
    \end{tabular*}
\end{table}

\begin{figure*}[t]
    \centering
    \includegraphics[width=\textwidth]{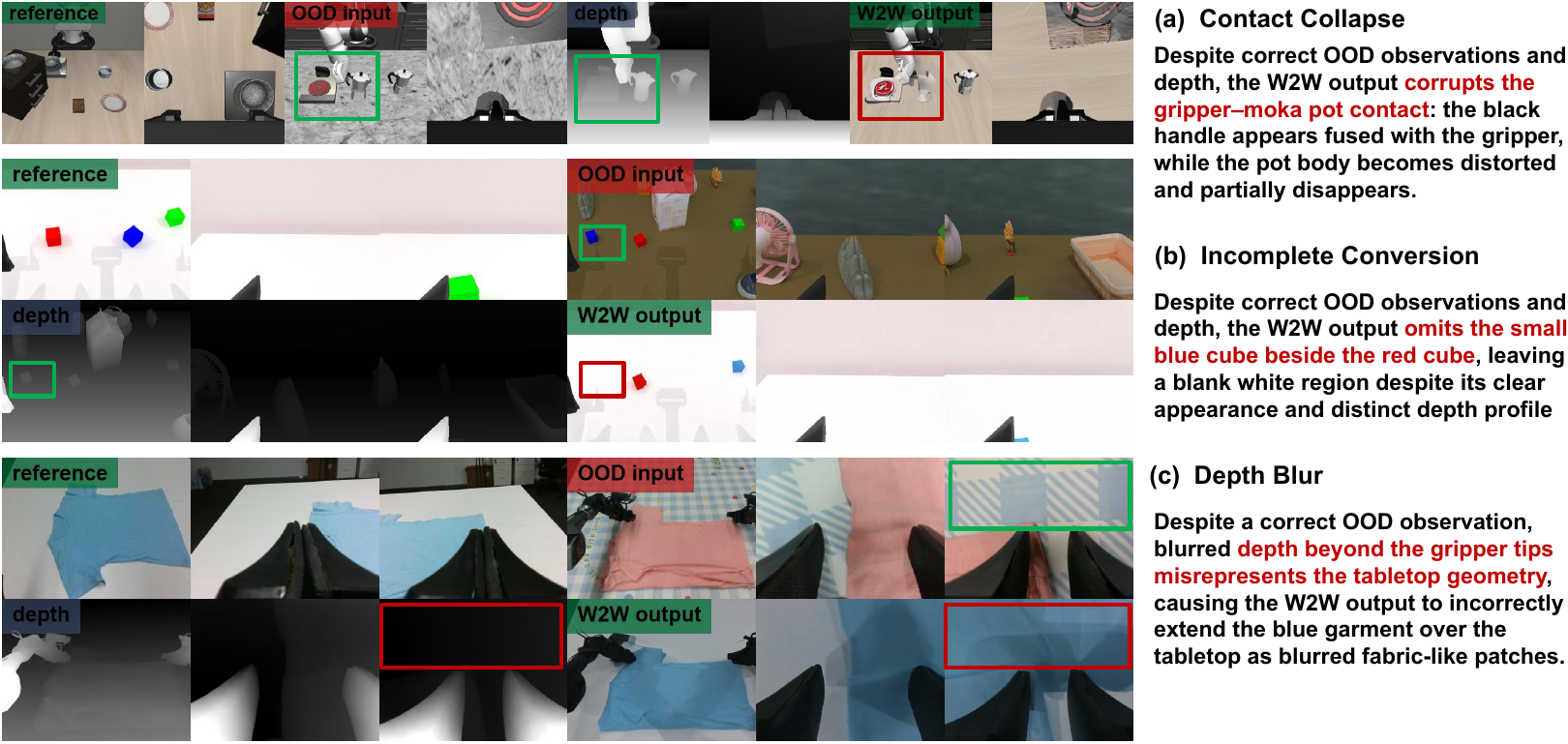}
    \caption{\textbf{Representative W2W failure cases.}
    Each case shows the reference, the OOD input, its estimated depth, and the
    W2W output: (a) contact collapse on LIBERO-Plus, (b) incomplete conversion
    on RoboTwin2.0, and (c) depth blur on the real robot.}
    \label{fig:error-analysis}
\end{figure*}

We evaluate the traditional baselines and ablations with a frozen VLA
($\pi_0$) and a frozen WAM (Fast-WAM) on 120 LIBERO-Plus episodes per factor
(\cref{tab:ablation-full,app:ablation-protocol}). Matched raw-policy runs
on the ablation subset yield three-factor means of 84.2\% and 60.0\%,
respectively. Every ablation translator is trained for the exact
same number of steps as the full model in \cref{tab:libero-plus}, ensuring a
controlled comparison of conditioning inputs.
Classical image processing---CLAHE~\citep{zuiderveld1994clahe}, non-local means
denoising~\citep{buades2005nlm}, and histogram
matching~\citep{gonzalez2018dip}---falls well below \method and frequently
degrades raw OOD performance (e.g., $66.7\%$ and $30.8\%$ under Background
histogram matching), confirming that pixel-level remapping cannot substitute
for generative observation rewriting.

Comparing the four \method ablations under identical training steps reveals the
role of each input:
(1) \emph{Depth only} collapses to $65.0\%$ / $47.5\%$ three-factor means,
because geometry without any target-domain appearance cue leaves visual
rendering severely under-determined;
(2) \emph{Reference+Depth} ($79.5\%$ / $60.8\%$) fails to consistently improve
over raw OOD, as a single episode-agnostic reference frame cannot disambiguate
task-object identities or scene layout in the current episode;
(3) \emph{Text+Depth} ($89.1\%$ / $78.3\%$) recovers substantial gains ($+4.9$
and $+18.3$ points over matched raw) by grounding object semantics and spatial
configuration, yet lacks fine-grained camera color and illumination statistics;
and (4) \emph{Text+Ref+RGB+Depth} ($85.8\%$ / $77.5\%$) underperforms
\emph{Text+Depth} across both policies because conditioning on the current OOD
RGB leaks shifted textures, lighting, and sensor noise back into the generated
view. Per-factor trends reinforce this mechanism: Fast-WAM under Noise rises
from $42.5\%$ (\emph{Depth only}) and $50.0\%$ (\emph{Reference+Depth}) to
$65.0\%$ with text, yet still requires the clean reference without OOD RGB to
suppress high-frequency corruption fully (\cref{tab:libero-plus}).
Overall, depth preserves spatial geometry, structured text anchors object
identity and layout, and the in-domain reference specifies camera-level
appearance while omitting raw OOD RGB prevents nuisance leakage---confirming
that the joint text+reference+depth prompt in \cref{tab:libero-plus} is the
most effective design across both policy families under the same training
budget.

\subsection{Error analysis and limitations}
\label{sec:error-analysis}

Examining failed translations across all three platforms reveals three
recurring failure modes (\cref{fig:error-analysis}):
\begin{itemize}[leftmargin=*,topsep=1pt,itemsep=1pt,parsep=0pt,partopsep=0pt]
    \item \textbf{(a) Contact collapse:} Gripper--object boundaries fuse,
    thin structures vanish, or contacted objects deform even when estimated
    depth preserves coarse geometry.
    \item \textbf{(b) Incomplete conversion:} Small task objects are omitted
    or local OOD regions remain unconverted despite valid conditioning inputs,
    losing task-critical content or retaining visual mismatch.
    \item \textbf{(c) Depth blur:} Overly smooth depth estimates near object
    or gripper edges propagate into the generated output and distort local
    contact geometry.
\end{itemize}
Manual inspection of all failure cases attributes $76\%$ to depth errors,
$13\%$ to contact collapse, and $11\%$ to incomplete conversion (shares among
failures rather than frame-level incidence). Under LIBERO-Plus Noise,
translation also turns $51$ successful $\pi_0$ episodes and $81$ successful
Fast-WAM episodes into failures (\cref{app:libero-diagnostics}), underscoring
that imperfect state retention can induce regressions.
HandWorldBench reports a related failure in generated hand--object interactions:
improved hand-pose control can coexist with inconsistent object states~\citep{wang2026handworldbench}.

\method targets nuisance visual shifts within a fixed task and embodiment;
task-relevant state changes as well as LIBERO-Plus Robot, Language, and Layout
remain outside its scope. Deployment requires an in-domain reference and incurs
substantial latency with our 38B proof-of-concept translator ($7.1$--$9.0$\,s
per query, increasing mean LIBERO $\pi_0$ episode time from $73.0$ to
$330.8$\,s; \cref{app:runtime-efficiency}), so we make no real-time claim and
view policy retraining on action-labeled variations as complementary when
available. Moreover, LIBERO-Plus adaptation is transductive, RoboTwin couples
visual and physical shifts, and real-robot evaluation spans one task over 30
OOD trials. \Cref{app:unperturbed,app:gt-depth,app:prompt-sensitivity}
report results on unperturbed observations, sensitivity to depth estimation,
and dependence on the structured description. Paired episode outcomes and
clean-scene reruns are reported in \cref{app:libero-diagnostics}.
Neither depth conditioning nor paired supervision
guarantees hallucination-free state; safety-critical use requires independent
sensing, collision monitoring, and fail-safe control, motivating explicit
losses on contact, object presence, and depth boundaries alongside faster
distilled translators with temporal coherence.

\section{Conclusion}
\label{sec:conclusion}

We introduced \methodfull{} (\method), an observation-centric interface that
rewrites OOD robot views toward the visual domain expected by a frozen policy.
The proof-of-concept translator combines current depth, an in-domain reference,
and structured appearance text without action labels or policy updates. Across
RoboTwin2.0, LIBERO-Plus, and held-out visual conditions of a real-robot cloth-
folding task, \method recovers substantial OOD competence across frozen VLAs and
WAMs. Matched ablations show that depth, reference, and structured text work
jointly, while excluding raw OOD RGB limits nuisance leakage.

Our claims are limited to fixed-embodiment visual shifts and quasi-static
execution; the 38B checkpoint establishes feasibility rather than real-time or
model-scale optimality. Faster translators with temporal and
multi-view coherence are natural next steps, together with
independent sensing and safety checks for hallucinated state.

{\small
\bibliographystyle{ieeenat_number}
\bibliography{references}
}

\clearpage
\appendix
\twocolumn[{\centering\phantomsection\addcontentsline{toc}{part}{Appendix}%
  {\LARGE\bfseries Appendix\par}\vspace{1em}}]
\begingroup
\newcommand{\field}[1]{\texttt{#1}}
\newcommand{\figuretwoinferencecaption}{%
  The inference column shows mixed-4B SFT outputs at step~66,000.}
\newcolumntype{Y}{>{\raggedright\arraybackslash}X}
\lstdefinestyle{fullprompt}{
  basicstyle=\ttfamily\normalsize,
  columns=fullflexible,keepspaces=true,breaklines=true,
  breakatwhitespace=true,showstringspaces=false,frame=none,tabsize=2
}
\newenvironment{promptlist}{\begin{itemize}}{\end{itemize}}
\newcommand{\promptlabel}[1]{\paragraph{#1}}
\newcommand{\promptcheck}[1]{\paragraph{#1}}
\newenvironment{promptblock}{\par}{\par}

\BeforeBeginEnvironment{lstlisting}{\par\noindent\begin{minipage}{\linewidth}}
\AfterEndEnvironment{lstlisting}{\end{minipage}\par}

\definecolor{promptbackground}{HTML}{EFF5FA}
\definecolor{promptborder}{HTML}{D9E5EF}
\newtcolorbox{completepromptpanel}{
  breakable,
  colback=promptbackground,colframe=promptborder,boxrule=.4pt,arc=0pt,
  left=6pt,right=6pt,top=6pt,bottom=6pt,
  fontupper=\normalfont\small
}

\section{Dataset sources and composition}
\label{appv15:sources}
\label{app:data}

We collect reference-aware embodied Transfer data from RoboTwin and LIBERO.
The datasets span bimanual and single-arm manipulation, diverse task objects,
and varied scene appearances (Figure~\ref{fig:appv15-sources}).

\textbf{RoboTwin} covers the 50 tasks of the co-training protocol, with
variation in object
inventories, workspace appearance, and manipulation state. Three synchronized
viewpoints capture the bimanual robot and its surroundings.
\textbf{LIBERO} covers 40 tasks and three OOD appearance categories: lighting
conditions, sensor noise, and background textures. These perturbations come
from LIBERO-Plus, the robustness extension of LIBERO. External and wrist views
capture the single-arm robot and task scene.

\begin{figure}[htbp]
  \centering
  \includegraphics[width=\linewidth]{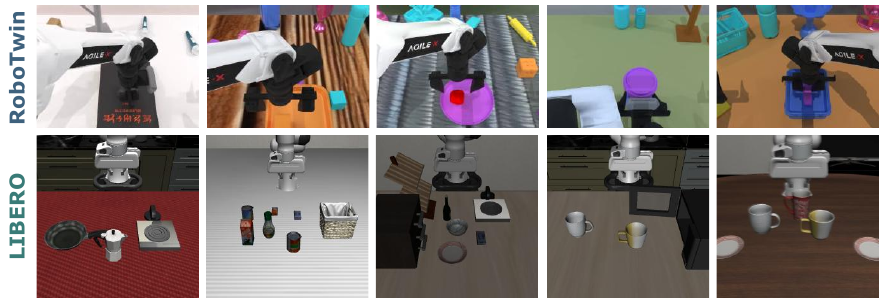}
  \caption{\textbf{Dataset sources and diversity.} Ten representative scenes
  illustrate the object, workspace, and appearance variation in RoboTwin (top)
  and LIBERO (bottom). LIBERO examples cover all three OOD categories.}
  \label{fig:appv15-sources}
\end{figure}

\paragraph{Dataset size after screening.}
\label{appv15:retention}
Table~\ref{tab:appv15-counts} reports the consolidated selection. Quality screening
retains 32,550 RoboTwin samples and 497,018 LIBERO samples. Reserving samples
close to the test distribution leaves 27,510 and 485,267 samples for SFT,
respectively.

\begin{table}[htbp]
  \caption{\textbf{Dataset size before and after screening.}}
  \label{tab:appv15-counts}
\label{tab:data-summary}
  \centering
  \setlength{\tabcolsep}{3pt}
  \begin{tabular*}{\linewidth}{@{\extracolsep{\fill}}lrrrr@{}}
    \toprule
    Dataset & Initial & Quality & Test-distribution & SFT \\
            & samples & exclusions & holdout & training \\
    \midrule
    RoboTwin & 45,226 & 12,676 & 5,040 & \textbf{27,510} \\
    LIBERO & 572,850 & 75,832 & 11,751 & \textbf{485,267} \\
    \bottomrule
  \end{tabular*}
\end{table}

\paragraph{Train--evaluation split and reference selection.}
The split is made at the trajectory level before frame sampling: a trajectory
contributes either to SFT or to the held-out/evaluation pool, never both. A
reference is selected by different rules in training and at deployment.
In training, the reference is a clean in-domain frame in the target
appearance taken far from the target in time or content
(\cref{sec:annotation}): it may come from another task with the same
appearance or from the same trajectory well before or after the target
frame, so it shows a different state and does not reveal the target
geometry. At deployment, it is a frame
from a disjoint in-domain rollout of the same task recorded before evaluation
(\cref{sec:transfer}), and it is never taken from the OOD evaluation
trajectory. \Cref{fig:ref-target} shows training examples in which reference
and target differ in state. The resulting generalization regime
is dataset-specific. The counts in Table~\ref{tab:appv15-counts} are
translator samples after screening and frame sampling; the episode and trial
counts in the evaluation protocol are separate quantities. A task or
appearance overlap between the reference pool and SFT is allowed by the
transductive setting, but no reference is taken from the OOD evaluation
trajectory itself.

\begin{figure}[!t]
  \centering
  \includegraphics[width=\linewidth]{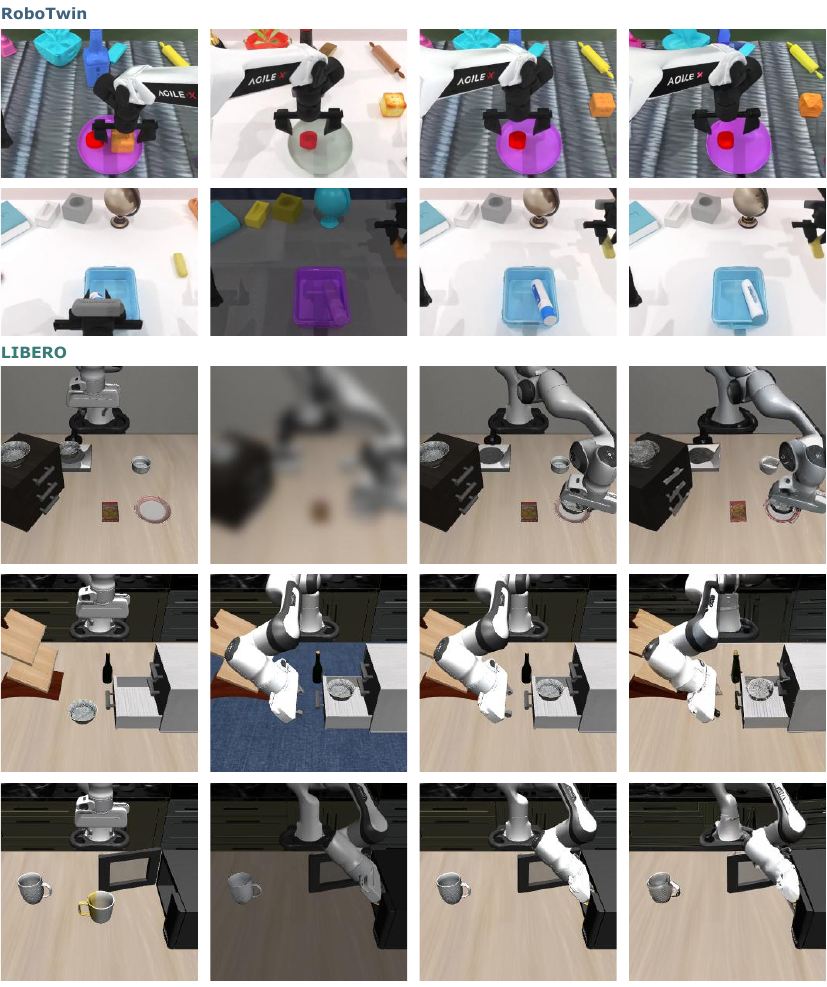}
  \caption{\textbf{Reference and target differ in state.} Training examples
  from RoboTwin (top two rows) and LIBERO (bottom three rows). Columns:
  in-domain reference, OOD input, \method output, and in-domain target.
  The reference shows another robot and object state than the target, so it
  supplies appearance but not geometry.}
  \label{fig:ref-target}
\end{figure}

\begin{itemize}[leftmargin=1.4em,itemsep=1pt,topsep=2pt]
    \item \textbf{RoboTwin2.0:} the $5{,}040$ test-distribution holdout is
    excluded from SFT. The policy follows the benchmark co-training protocol
    (50 clean demonstrations per task and 100 evaluation trials per task), so
    this is not a task-disjoint claim; the randomized test is a mixed shift
    that includes physical changes and task-relevant clutter.
    \item \textbf{LIBERO-Plus:} the $11{,}751$ holdout is trajectory-disjoint,
    but the translator corpus is collected from the benchmark's official task
    configurations. Tasks and appearance configurations can therefore overlap
    between SFT and evaluation; we call this \emph{transductive target-domain
    visual adaptation}, not fully unseen-domain generalization.
    \item \textbf{Real robot:} no real-robot frames enter translator SFT.
    The policy sees only 511 in-domain episodes during post-training, and the
    cloth colors, tabletop, illumination, and 30 OOD evaluation trajectories
    are held out. The task and embodiment remain shared by design, so this is
    zero-shot with respect to the real-robot visual conditions and trajectories.
\end{itemize}
\Cref{tab:overlap} summarizes these relationships.

\begin{table}[htbp]
  \caption{\textbf{Overlap between translator SFT and evaluation.} In every
  setting the deployment reference is a frame from a disjoint in-domain
  rollout, never from the evaluation trajectory.}
  \label{tab:overlap}
  \centering
  \scriptsize
  \setlength{\tabcolsep}{2.5pt}
  \begin{tabular*}{\linewidth}{@{\extracolsep{\fill}}llll@{}}
    \toprule
    & \textbf{RoboTwin2.0} & \textbf{LIBERO-Plus} & \textbf{Real robot} \\
    \midrule
    Eval.\ trajectories in SFT & No (holdout) & No & No real frames \\
    Tasks shared with SFT & Yes & Yes & No real-robot SFT \\
    OOD appearances in SFT & Not claimed disjoint & Can overlap & No (held out) \\
    Regime & Mixed shift & Transductive & Visual transfer \\
    \bottomrule
  \end{tabular*}
\end{table}

\section{Structured appearance annotation}
\label{appv15:annotation}
\label{app:annotation}
\label{appv15:prompts}

We use Qwen3.8-Flash~\citep{qwen2026qwen38next} in a two-request annotation pipeline. The task instruction
and task-object information establish relevance and physical-instance count;
the complete target video, sampled at 1~FPS including its beginning and terminal
state, supplies visual evidence. Generation and independent review share these
inputs, while review additionally receives the generated JSON.

\begin{center}
\setlength{\tabcolsep}{5pt}
\begin{tabularx}{\linewidth}{@{}YYY@{}}
\toprule
\textbf{1\enspace Generate} $\rightarrow$ &
\textbf{2\enspace Review} $\rightarrow$ &
\textbf{3\enspace Assemble} \\
Video + task information &
Same inputs + annotation &
Retained appearance fields \\
Static appearance JSON &
Five checks, issues, confidence &
Scene text + reference + depth \\
\bottomrule
\end{tabularx}
\end{center}
Review is bound to the SHA-256 hash of the generated annotation. Only appearance fields enter
the scene text; review, warnings, and thinking remain metadata.

\subsection{Qwen generation prompt}
\label{appv15:full-generation}
\begin{completepromptpanel}
\begin{promptblock}
Describe the persistent visual appearance of one complete TARGET video and return an English JSON annotation.\par
\end{promptblock}

\promptlabel{The user message supplies:}
\begin{promptlist}
\item the authoritative task instruction;
\item authoritative task-object entity information;
\item the complete TARGET video sampled at 1 FPS, including the beginning and the true terminal state.
\end{promptlist}

Inspect the complete video before deciding object identity, physical-instance count, or appearance. Produce one static annotation that represents the entire video.\par

Use the task instruction and task-object information to determine which non-robot physical entities are required by the task and how many instances are involved. Use the video as the authority for visible appearance.\par

Place every manipulated object, destination object, receptacle, and task fixture in task\_objects.objects. Preserve the correct physical-instance count and the supplied entity order. Use concise natural-English entity names. Distinguish repeated instances with stable natural descriptions or neutral instance numbers. When repeated instances have similar shape, include a coarse, frame-robust identity anchor in the entity name when it is needed to bind appearance (for example, ``the red cup on the left'' or ``the blue cup near the rear fixture''). Do not use exact coordinates, poses, or transient locations as anchors.\par

Place persistent visible non-robot objects that are unrelated to the task in irrelevant\_objects. Place attached components within the appearance description of their parent object. Place robot components only in task\_objects.robot. Describe each physical object once.\par

Write persistent visual attributes: identity, color, material, texture, pattern, geometry, surface finish, translucency, illumination, and other stable visible properties. Omit precise positions, directions, poses, actions, task progress, contact states, grasp states, containment states, temporal events, and frame-specific observations. A coarse identity anchor is the only permitted spatial cue, and is allowed only when it is necessary to disambiguate repeated task objects.\par

Apply the static-appearance rule to every descriptive field, including scene\_description, workspace, task\_objects, irrelevant\_objects, lighting, and background. Write an appearance inventory rather than a scene layout or action summary. Remove clauses such as "on the table", "near the robot", "behind the arm", "visible in the background", "resting", "positioned", "moves", "holds", "grasps", or "interacts with", except for a short, stable identity anchor in a task-object entity name when it is required to distinguish same-shaped instances.\par

For example, write: "Dark grey cabinetry with smooth panels and silver handles."\par

Do not write: "Dark grey cabinetry visible behind the robot." "The robot moves toward the cup." "The gripper holds the bottle."\par

Use natural descriptive language throughout the annotation. Omit dataset names, variant labels, task names, copied instructions, internal entity identifiers, episode or trajectory identifiers, sample or asset identifiers, paths, seeds, hashes, timestamps, frame numbers, sampling metadata, and camera metadata.\par

\begin{promptblock}
\promptlabel{Fields:}
\begin{promptlist}
\item \textbf{scene\_description}: a concise static summary of the scene type and persistent visual inventory.
\item \textbf{workspace}: the manipulation surface's persistent color, material, texture, pattern, and finish.
\item \textbf{task\_objects.robot}: the robot's persistent visible colors, materials, surface finishes, structural appearance, wrist, gripper, and end-effector appearance.
\item \textbf{task\_objects.objects}: task-required non-robot objects and fixtures, each with a natural-English entity name and persistent appearance.
\item \textbf{irrelevant\_objects}: other persistent visible non-robot objects, each with a natural-English entity name and persistent appearance. Use [] when none are present.
\item \textbf{lighting}: persistent brightness, softness, color cast, highlights, and shadow characteristics.
\item \textbf{background}: persistent colors, materials, textures, patterns, and finishes of the surrounding environment.
\item \textbf{annotation\_warnings}: concise uncertainty notes about identity, count, color, material, or inconsistent visual evidence. Use [] when there is no material uncertainty.
\end{promptlist}
\end{promptblock}

Use conservative descriptions supported by the complete video. Record remaining uncertainty in annotation\_warnings. Return only JSON with exactly this structure:\par

\begin{lstlisting}[style=fullprompt]
{
  "scene_description": "",
  "workspace": "",
  "task_objects": {
    "robot": "",
    "objects": [{"entity": "", "appearance": ""}]
  },
  "irrelevant_objects": [{"entity": "", "appearance": ""}],
  "lighting": "",
  "background": "",
  "annotation_warnings": []
}
\end{lstlisting}

\end{completepromptpanel}

\subsection{Qwen independent-review prompt}
\label{appv15:full-review}
\begin{completepromptpanel}
\begin{promptblock}
Independently review a static appearance annotation against one complete TARGET video.\par
\end{promptblock}

\promptlabel{The user message supplies:}
\begin{promptlist}
\item the authoritative task instruction;
\item authoritative task-object entity information;
\item the complete TARGET video sampled at 1 FPS, including the beginning and the true terminal state;
\item the generated annotation.
\end{promptlist}

Inspect the complete video and review the annotation as supplied. Return an assessment without rewriting the annotation.\par

\promptlabel{Check five aspects:}

\promptcheck{1. task\_object\_alignment}
Verify that task\_objects.objects contains every manipulated object, destination object, receptacle, and task fixture required by the task, with the correct identity and physical-instance count. Verify that unrelated visible objects are assigned to irrelevant\_objects and that attached components are represented within their parent object.\par

\promptcheck{2. appearance\_accuracy}
Check scene, workspace, robot, task-object, irrelevant-object, lighting, and background descriptions against the complete video. Check identity, count, color, material, texture, pattern, geometry, surface finish, translucency, illumination, and other claimed persistent properties. For repeated same-shaped task objects, check that any coarse identity anchor is visible, stable, and sufficient to bind the appearance to the correct instance without encoding exact pose or layout. Identify omissions, duplicates, contradictions, and unsupported detail.\par

\promptcheck{3. static\_appearance}
Verify that descriptive fields contain persistent appearance rather than precise positions, directions, poses, actions, task progress, contact states, grasp states, containment states, temporal events, or frame-specific observations. A short coarse identity anchor is allowed only when it disambiguates repeated task objects.\par

\promptcheck{4. scene\_fields}
Verify that every required field is substantive and internally consistent. Check that entity names use natural English and that annotation\_warnings contains only genuine uncertainty. Flag dataset names, variant labels, task names, copied instructions, internal identifiers, episode or trajectory identifiers, sample or asset identifiers, paths, seeds, hashes, timestamps, frame numbers, sampling metadata, and camera metadata.\par

\promptcheck{5. video\_coverage}
Verify that the annotation represents the complete video rather than one isolated moment. Use evidence across the sequence to assess objects that are partially visible or occluded in individual frames.\par

For every concrete problem, add one issue containing a field path and a concise problem description. Use an empty issues array when there are no concrete problems.\par

confidence is the confidence that the annotation can be reused unchanged for the complete video:\par
\begin{promptlist}
\item 0.90-1.00: identities, counts, appearance, scene fields, and static wording are accurate and complete.
\item 0.60-0.89: the core annotation is correct with minor uncertainty or isolated imprecision.
\item 0.30-0.59: an important identity, count, scene field, or appearance detail is missing, ambiguous, or inaccurate.
\item 0.00-0.29: a required object is absent or wrong, major objects are misclassified, or substantial unsupported, dynamic, or spatial content is present.
\end{promptlist}

Use the most serious finding to determine confidence. Return only JSON with exactly this structure:\par

\begin{lstlisting}[style=fullprompt]
{
  "analysis": {
    "task_object_alignment": "",
    "appearance_accuracy": "",
    "static_appearance": "",
    "scene_fields": "",
    "video_coverage": ""
  },
  "issues": [{"field": "", "problem": ""}],
  "confidence": 0.0
}
\end{lstlisting}

\end{completepromptpanel}

\paragraph{Scope of the review.}
A valid JSON structure is not sufficient evidence of a correct annotation.
Object identity and appearance must remain supported across the sequence,
including frames in which an object is partly occluded. Confidence refers to
reuse of the supplied annotation, not to a single frame or an individual
attribute. Because the review is hash-bound, its conclusions do not
automatically extend to an edited version of the JSON.

\paragraph{Automatic screening threshold.}
The review rubric checks task-object alignment, appearance accuracy,
static appearance, scene-field consistency, and video coverage, and
instructs the reviewer to determine the score from the most serious
identified issue. Even largely correct annotations with minor uncertainty
or isolated imprecision belong to the $0.60$--$0.89$ band under these rules.
We therefore set the threshold to $0.9$, the lower bound of the
highest-quality band, to select annotations that meet the rubric's
criteria for reuse without modification.

\paragraph{Human inspection.}
Following automatic screening, five members of the research team each
independently inspected 1,000 sampled video--annotation pairs from the
retained data, comparing the annotations with the corresponding videos
and task information. The inspection focused on object identities and
counts, visually supported appearance descriptions, and the exclusion
of transient information such as positions, actions, and contact states.

\paragraph{Structured output.}
Generation yields the appearance inventories used to assemble SFT scene text.
Scene and workspace descriptions establish the visual setting; task objects
and unrelated objects separate entity roles; lighting and background describe
the environment. Equal row heights make corresponding fields comparable
without shortening either inventory. Blank space reflects different amounts
of content, not an absent field or an additional object.

\section{From annotation to SFT}
\label{appv15:assembly}
\label{app:assembly}
\label{appv15:full-prompts}
\label{app:full-prompts}

The SFT sequence is scene text $\rightarrow$ appearance reference
$\rightarrow$ current depth $\rightarrow$ target RGB. The source RGB is not a
condition; it enters only through the depth that Depth Anything~3
(\texttt{DA3-LARGE-1.1})~\citep{lin2025depthanything3} estimates from it,
stored as inverse depth so that brighter pixels are nearer. The same estimator
produces the depth of the source view in training and of the raw OOD view at
deployment. The scene text is tokenized by the text tokenizer; the reference
and the depth are encoded by the frozen VQ encoder, each introduced by its
label (\texttt{TARGET APPEARANCE REFERENCE:} or \texttt{CURRENT DEPTH:}) and a
visual placeholder, and the generated target tokens are enclosed by the output
markers of the runtime prompt below. Condition tokens use standard causal
attention, and target tokens follow the step mask of \cref{eq:step-mask}.
Multi-view observations are tiled in a fixed view order into one canvas: two
$256\times256$ views ($512\times256$) on LIBERO and three $320\times240$ views
($960\times240$) on RoboTwin and the real robot. Figure~\ref{fig:appv15-annotation}
shows the scene-text fields; target RGB is supervision.
\subsection{Depth estimation and normalization}
\label{app:depth-normalization}

For RoboTwin, LIBERO, and the real robot, we use the same frozen Depth
Anything~3 model (\texttt{DA3-LARGE-1.1})~\citep{lin2025depthanything3} to
estimate depth from the source RGB in training and from the raw OOD RGB at
deployment. Each camera view $v$ is processed separately at each time step,
before the resulting depth images are tiled into the multi-view canvas. Given
the estimated depth $d_v(x,y)$, we first form inverse depth $u_v(x,y)$, then
normalize it using the 2nd and 98th percentiles of that view:
\[
\begin{aligned}
u_v(x,y)&=\frac{1}{\max\!\left(d_v(x,y),\,10^{-8}\right)},\\
a_v&=Q_{0.02}(u_v), \qquad b_v=Q_{0.98}(u_v),\\
I_v(x,y)&=
\begin{cases}
\left\lfloor 255\,
\operatorname{clip}\!\left(
\dfrac{u_v(x,y)-a_v}{b_v-a_v},\,0,\,1
\right)\right\rfloor, & b_v>a_v,\\
0, & b_v\le a_v.
\end{cases}
\end{aligned}
\]
Here $Q_p$ denotes the $p$-quantile over pixels in the current view. The
result is an 8-bit grayscale depth condition $I_v$ in which nearer surfaces
are brighter. If the percentile range collapses, we set the image to zero.
The same preprocessing is applied to training and deployment observations.

\subsection{Translator configuration}
\label{app:config}

\Cref{tab:translator-config} lists the translator configuration. The visual
tokenizer compresses each spatial dimension by $16$, so the two canvases give
$32\times16$ and $60\times15$ target-token grids, decoded in $N=47$ and $N=74$
anti-diagonal steps. The fusion gate is one scalar per target position,
predicted by an MLP with a sigmoid output from the horizontal hidden state of
the left neighbor and the vertical hidden state of the upper neighbor; the
first row and column use the horizontal and vertical heads alone. The gate,
both heads, and the backbone receive gradients only through the fused
cross-entropy of \cref{eq:transfer-loss}.

\begin{table*}[t]
    \centering
    \small
    \setlength{\tabcolsep}{5pt}
    \renewcommand{\arraystretch}{1.1}
    \caption{\textbf{Translator configuration.}}
    \label{tab:translator-config}
    \begin{tabular}{ll}
        \toprule
        \textbf{Item} & \textbf{Value} \\
        \midrule
        Initialization & Xiaomi-Robotics-U0-FlashAR, 38B~\citep{zhou2026flashar,li2026xiaomiroboticsu0} \\
        Visual tokenizer & IBQ, $16\times16$ compression, $131{,}072$-entry codebook \\
        Canvas / token grid, LIBERO & $512\times256$ / $32\times16$ \\
        Canvas / token grid, RoboTwin and real robot & $960\times240$ / $60\times15$ \\
        Depth estimator & Depth Anything~3 (\texttt{DA3-LARGE-1.1})~\citep{lin2025depthanything3}, inverse depth \\
        Objective & Fused cross-entropy on target tokens (\cref{eq:transfer-loss}) \\
        Fusion gate & $\sigma(\mathrm{MLP})$ of neighboring hidden states, per position \\
        Inference backend & vLLM with anti-diagonal scheduling \\
        Trained modules & Backbone, horizontal and vertical heads, fusion gate \\
        Frozen modules & VQ encoder and decoder, text tokenizer, Depth Anything~3 \\
        Optimizer & AdamW ($\beta_1{=}0.9$, $\beta_2{=}0.95$), weight decay $0.01$, clipping $1.0$ \\
        Learning rate & Constant $1\times10^{-6}$, no warm-up or decay \\
        Precision & BF16 compute and communication; FP32 weights and optimizer states \\
        Parallelism & FSDP full sharding with CPU offload and activation checkpointing \\
        \bottomrule
    \end{tabular}
\end{table*}

\subsection{SFT runtime prompt}
\label{appv15:full-runtime}
\begin{completepromptpanel}
\begin{promptblock}
You are an advanced controllable image generation model. You will receive a scene description, a TARGET APPEARANCE REFERENCE grid, and a CURRENT DEPTH grid. Generate a corresponding photorealistic RGB grid with the same canvas and grid layout as the depth input. Maintain consistent identity, appearance, and geometry across the complete output grid.\par
\end{promptblock}
\promptlabel{The condition order is:}
\textbf{1. scene text;}\par\nopagebreak
\textbf{2. TARGET APPEARANCE REFERENCE;}\par\nopagebreak
\textbf{3. CURRENT DEPTH;}\par\nopagebreak
\textbf{4. generated RGB output.}\par\nopagebreak

The TARGET APPEARANCE REFERENCE is an RGB appearance reference, not a depth map. Its primary role is to provide evidence of color, material, texture, surface finish, gloss, and reflectance. It may come from another time and may show different object poses, robot configurations, occlusions, action phases, or object inventory. These differences do not define the output geometry or object inventory.\par

The CURRENT DEPTH grid is the primary authority for the output viewpoint and scene geometry, including shape, size, object count, pose, position, orientation, visibility, spatial relationships, and contact state. Brighter depth pixels represent nearer surfaces and darker pixels represent farther surfaces.\par

When the Irrelevant Objects field contains entries, render those objects using their described appearance and the current depth geometry. When this field is empty, remove objects irrelevant to the described task or target scene, including those present in the depth input, and replace their regions with a natural continuation of the surrounding background without preserving their shapes or spatial footprints.\par

Transfer color, material, texture, pattern, surface finish, and reflectance from the reference only between semantically corresponding objects or surfaces. Spatial overlap alone does not establish correspondence. Ignore appearance evidence from reference-only or unrelated content.\par

Use each task-object entity name and its coarse identity anchor as a correspondence key. When two current objects have similar shape or depth, assign the described color and material to the depth instance matching that key rather than to the nearest or most salient instance. The current depth remains authoritative for position, pose, count, contact, and visibility; an identity anchor must never move an object or change task state. Preserve task-relevant colors and identities named by the instruction. If correspondence remains ambiguous, do not make an arbitrary identity swap.\par

For a current object or surface without reliable reference correspondence, use its scene-text description. If the text does not specify its appearance, generate a plausible appearance consistent with the current workspace, lighting, and background.\par

The Viewpoint field describes the output camera viewpoint. When Viewpoint is empty, use the default camera setting.\par

\begin{lstlisting}[style=fullprompt]
Image Style: Simulator.
Viewpoint: {viewpoint}
Scene Description: {scene_description}
Workspace: {workspace}
Task objects: robot: {robot}; {task_objects}
Irrelevant objects: {irrelevant_objects}
Lighting: {lighting}
Background: {background}

TARGET APPEARANCE REFERENCE:
<|VIS_PLH|>

CURRENT DEPTH:
<|VIS_PLH|>

<|extra_100|><|VIS_PLH|><|extra_101|>
\end{lstlisting}

\end{completepromptpanel}

\begin{figure}[!t]
  \centering
  \includegraphics[width=\linewidth,height=.78\textheight,keepaspectratio]{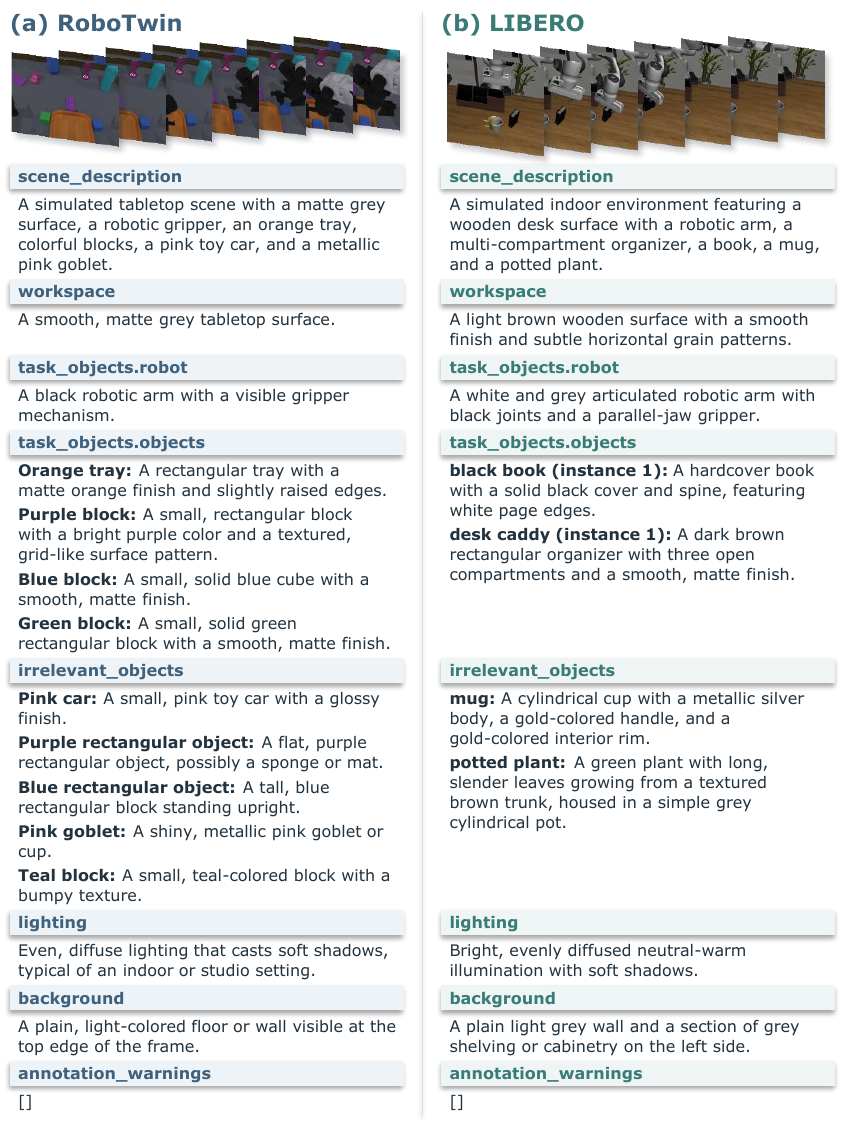}
  \caption{\textbf{Paired appearance inventories.}
   All displayed field values are taken directly from the annotations.}
  \label{fig:appv15-annotation}
\end{figure}

\endgroup

\section{Evaluation protocols and additional results}
\label{app:libero}

\subsection{Evaluation protocols and metrics}
\label{app:eval-details}

\paragraph{Matched evaluations.}
Every comparison holds the policy checkpoint, language instruction,
proprioception interface, action postprocessing, initial reset, and environment
seed fixed and changes only the RGB observation passed to the policy: (i) the
raw observation or (ii) its \method translation. The translator is fixed
before evaluation, and its training uses no evaluation actions or success
labels. On RoboTwin2.0, following the co-training protocol, policies use
50 clean demonstrations per task across 50 tasks and are evaluated for
100 trials per task in clean (C2C) and randomized (C2R) environments, with the
three camera streams translated at native resolution.
LIBERO-Plus uses its official task configurations and success predicates.
On both simulation benchmarks, each raw / \method pair is rerun from identical
resets and seeds; closed-loop states may still diverge after the first
different action.
The real-robot trials keep the instruction, task geometry, initial-state
distribution, and terminal-fold success criterion and run ten trials per
condition and method.

These comparisons span three related generalization regimes. The full RoboTwin
randomized split contains appearance variation, task-relevant clutter, and
physical changes; overall C2R therefore measures robustness to this combined
shift. The translator corpus for LIBERO-Plus was collected from its official
configurations, so tasks and appearance configurations can overlap with
evaluation and we label this experiment \emph{transductive target-domain
visual adaptation}. The real-robot evaluation is different: no real-robot
frames enter translator SFT, the policy is trained only on its 511 in-domain
episodes, and the shifted cloth colors, tabletop, illumination, and OOD
trajectories are held out. On the real robot, the cloth-color and tabletop
conditions include entity replacement; the same replacement is used for both
methods, so the paired comparison exposes the same visual--physical shift.

\par\addvspace{0pt}\noindent\textbf{Metrics.}\enspace%
The primary metric is task success rate (\%). We report absolute changes in
percentage points. LIBERO-Plus Avg.\ is the unweighted mean of Light,
Background, and Noise; real-robot Overall OOD pools the shifted conditions.
Simulation entries in the main tables are means over three independent runs;
seeds, episode counts, and confidence intervals are summarized in
\cref{app:run-stats}.

\subsection{Seeds, repeated runs, and confidence intervals}
\label{app:run-stats}

Raw and \method runs of a policy share the task configuration, initial
reset, and evaluation seed: simulator seed 0 on RoboTwin2.0 and
$10{,}000$ on LIBERO-Plus. Because GPU inference and
simulation are not bit-reproducible, simulation evaluations are run three
times and averaged. Paired LIBERO-Plus changes are reported with 95\%
Newcombe intervals (\cref{tab:libero-outcomes}), and real-robot results with
successes, trials, and 95\% Wilson intervals.

\subsection{Checkpoints and local remeasurement}
\label{app:baseline-sources}
The RoboTwin comparison uses X-VLA~\citep{zheng2026x},
ABot-M0~\citep{yang2026abot}, Fast-WAM~\citep{fastwam2026},
OpenWAM-$\alpha$~\citep{openwam2026}, $\pi_{0.5}$~\citep{pi05}, and
X-WAM~\citep{xwam2026}.
The LIBERO-Plus comparison uses OpenVLA-OFT~\citep{kim2025fine},
StarVLA~\citep{community2026starvla}, ABot-M0,
OpenWAM-$\alpha$, $\pi_0$~\citep{black2024pi0}, and Fast-WAM.
For every listed checkpoint we locally remeasure Clean / Original success and
the corresponding per-factor scores on our machines under the official
benchmark protocols; for the paired evaluation rows ($\pi_{0.5}$ and X-WAM on
RoboTwin2.0; $\pi_0$ and Fast-WAM on LIBERO-Plus), we evaluate the same
checkpoints again with the \method front-end under matched seeds.
Training of the real-robot $\pi_{0.5}$ checkpoint is given in
\cref{app:real-pi05}.
The two benchmark tables retain their own training and evaluation protocols; a
shared policy name does not imply an identical checkpoint across datasets.

\subsection{Real-robot \texorpdfstring{$\pi_{0.5}$}{pi0.5} checkpoint}
\label{app:real-pi05}

The real-robot policy is a $\pi_{0.5}$ checkpoint post-trained on 511
cloth-folding episodes collected in one setup. Each step provides three RGB
views, resized to $224\times224$, and a 14-dimensional joint-angle state. The
policy predicts 14-dimensional joint-angle actions over a horizon of 50, with
delta-joint action targets.

Training runs for 80{,}000 steps on eight GPUs, with a per-GPU batch size of
16 and a global batch size of 128; the evaluated checkpoint is saved at step
80{,}000. The run takes about 36 hours with fused AdamW (weight decay
$1\times10^{-10}$), gradient clipping at 1.0, and gradient checkpointing. The
learning rate warms up for 1{,}000 steps to $5\times10^{-5}$, then decays over
50{,}000 steps to $5\times10^{-6}$.

\subsection{LIBERO-Plus protocol}
\label{app:libero-protocol}

LIBERO-Plus treats the unperturbed task as the reference and varies one factor
at progressive difficulty levels~\citep{fei2026liberoplus}. The factors have
different causal status:
\begin{itemize}[leftmargin=1.4em,itemsep=1pt,topsep=2pt]
    \item \textbf{Camera}: position, orientation, and field of view;
    \item \textbf{Robot}: initial manipulator state;
    \item \textbf{Language}: semantically equivalent instruction rewrites;
    \item \textbf{Light}: intensity, direction, color, and shadows;
    \item \textbf{Background}: scene and surface textures;
    \item \textbf{Noise}: photometric corruption and blur; and
    \item \textbf{Layout}: distractors and target-object displacement.
\end{itemize}
\Cref{tab:libero-plus} reports Light, Background, and Noise separately;
``Avg.'' is their unweighted mean, not the benchmark's seven-factor overall
score. For every listed checkpoint we locally remeasure Original and the
three factor scores on our machines, then evaluate the matched \method
front-end under the same task configuration, initial state, and seed.
The local comparison uses $1{,}142$ Light, $1{,}076$ Background, and
$1{,}601$ Noise episodes per policy and condition; seeds, three-run means,
and confidence intervals for the main tables are deferred to
\cref{app:run-stats}.
Each raw outcome is paired with its \method outcome.
The total number of \method successes equals retained raw successes plus
rescued raw failures. The clean-scene diagnostic in
\cref{tab:libero-outcomes} evaluates only episodes that fail in both runs;
episodes that succeed in the raw run but fail with \method are excluded
from this diagnostic. It therefore does not estimate clean success over all
\method failures or over the full test set.

\paragraph{Table conventions.}
Red downward superscripts report descriptive gaps from the locally
remeasured Original (or Clean) score to each factor; darker red cells
indicate larger gaps. Green upward superscripts report paired \method gains
over the corresponding local raw run. Both differences are computed from
displayed success rates in percentage points. Original / Clean is excluded
from Avg.; the \method rows leave that column unreported when no full-set
unperturbed \method evaluation is run.

\subsection{LIBERO-Plus paired outcomes and failure diagnosis}
\label{app:libero-diagnostics}

\begin{table*}[t]
    \centering
    \footnotesize
    \setlength{\tabcolsep}{2pt}
    \renewcommand{\arraystretch}{1.12}
    \caption{\textbf{Paired LIBERO-Plus outcomes and failure diagnosis.}
    Outcomes are counts / eligible episodes (percentages); clean-scene success
    is evaluated on failures shared by both runs. The last column gives the
    paired success change in percentage points with its 95\% Newcombe interval,
    computed from these counts.}
    \label{tab:libero-outcomes}
    \begin{tabular*}{\textwidth}{@{\extracolsep{\fill}}lrrrrr@{}}
        \toprule
        \textbf{Perturbation} & \shortstack{\textbf{Raw}\\\textbf{success}} &
        \shortstack{\textbf{Failure}\\\textbf{rescue}} &
        \shortstack{\textbf{Success}\\\textbf{retention}} &
        \shortstack{\textbf{Clean-scene}\\\textbf{success}} &
        \shortstack{\textbf{Paired change}\\\textbf{[95\% CI]}} \\
        \midrule
        \multicolumn{6}{c}{\textbf{$\pi_0$ (VLA)}} \\
        \midrule
        Light & 994/1142 (87.0\%) & 89/148 (60.1\%) &
        994/994 (100.0\%) & 21/59 (35.6\%) & $+7.8$ [6.3, 9.5] \\
        Background & 868/1076 (80.7\%) & 139/208 (66.8\%) &
        868/868 (100.0\%) & 18/69 (26.1\%) & $+12.9$ [11.0, 15.0] \\
        Noise & 1281/1601 (80.0\%) & 215/320 (67.2\%) &
        1230/1281 (96.0\%) & 51/105 (48.6\%) & $+10.2$ [8.3, 12.2] \\
        \midrule
        \multicolumn{6}{c}{\textbf{Fast-WAM (WAM)}} \\
        \midrule
        Light & 1055/1142 (92.4\%) & 72/87 (82.8\%) &
        1055/1055 (100.0\%) & 12/15 (80.0\%) & $+6.3$ [5.0, 7.9] \\
        Background & 633/1076 (58.8\%) & 358/443 (80.8\%) &
        633/633 (100.0\%) & 81/85 (95.3\%) & $+33.3$ [30.4, 36.1] \\
        Noise & 1009/1601 (63.0\%) & 480/592 (81.1\%) &
        928/1009 (92.0\%) & 85/112 (75.9\%) & $+24.9$ [22.3, 27.5] \\
        \bottomrule
    \end{tabular*}
\end{table*}

\paragraph{Success, rescue, and retention.}
\Cref{tab:libero-plus} shows that \method raises mean success from $82.6\%$
to $92.9\%$ for $\pi_0$ and from $71.4\%$ to $92.9\%$ for Fast-WAM.
To separate recovered failures from lost successes, \cref{tab:libero-outcomes}
reports \emph{failure rescue}: episodes that fail under the raw policy but
succeed with \method, divided by all raw-policy failures; and
\emph{success retention}: episodes that succeed in both runs, divided by all
raw-policy successes. These rates condition on outcomes in the raw OOD run;
success retention therefore differs from the ID success-rate change defined
in \cref{app:eval-details}.
\method rescues $60.1$--$67.2\%$ of $\pi_0$ failures and
$80.8$--$82.8\%$ of Fast-WAM failures across the three factors.
Both policies retain every raw success under Light and Background.
Under Noise, retention falls to $96.0\%$ and $92.0\%$, respectively:
$51$ previously successful $\pi_0$ episodes and $81$ Fast-WAM episodes fail
with translation. The rescued episodes still outweigh these regressions:
every paired change in \cref{tab:libero-outcomes} has a 95\% interval above
zero, and the three-factor means rise by $10.3$ $[9.3, 11.4]$ points for
$\pi_0$ and $21.5$ $[20.1, 22.9]$ points for Fast-WAM. The losses nonetheless
show that aggregate gains do not imply uniformly beneficial translation.

\paragraph{Diagnosing persistent failures.}
We measure \emph{clean-scene success on persistent failures} to diagnose
errors that remain after translation. For episodes that fail in both the
raw and \method runs, we rerun the policy after removing lighting,
background, or noise perturbations in the
simulator, supplying clean observations directly. Each entry reports clean
successes divided by the number of these persistent failures. In particular,
the Noise denominators are $105$ for $\pi_0$ and $112$ for Fast-WAM; they
exclude the $51$ and $81$ regressions above. A clean success suggests that
\method has not fully removed the visual mismatch or has introduced an
artifact. Continued failure under clean observations is more consistent with
a limitation of the policy on that task. This diagnostic provides evidence
about the source of failure, rather than a definitive causal attribution.

For $\pi_0$, only $26.1$--$48.6\%$ of persistent failures succeed in clean
scenes, suggesting that further visual correction alone may not resolve most
of this subset. For Fast-WAM, clean success reaches $75.9$--$95.3\%$, leaving
more room to recover existing competence through better observation
translation. This difference is relevant to the two policy families:
$\pi_0$ couples a vision--language backbone to action generation, whereas
Fast-WAM learns control with video-based world modeling
\citep{black2024pi0,fastwam2026}. Both still depend on visual inputs, and both
benefit from the same input-level adaptation. The higher failure-rescue and
clean-scene success rates for Fast-WAM on its respective failure subsets
suggest a greater contribution from visual mismatch in these evaluated
episodes; they do not establish an inherent
advantage or limitation of either model family.

\subsection{Latency and execution efficiency across environments}
\label{app:runtime-efficiency}

\Cref{tab:runtime-libero,tab:runtime-robotwin-real} report execution costs
on episodes that succeed both with and without \method. This same subset
is used for control steps, policy calls, and all timing measurements,
including LIBERO-Plus Noise. Triplets give mean raw / \method{} / change
(\method minus raw), rounded to one decimal place; changes are computed
before rounding. LIBERO-Plus macro averages weight the three factors equally.

Control steps count executed actions. A policy call supplies an action chunk:
50 actions on RoboTwin and 24 executed control steps on the real robot.
Episode time includes translation, whose accumulated cost is reported for
\method only and is zero for the raw policy. RoboTwin episode times are
estimates; real-robot timings cover the effective execution phase.

\begin{table*}[t]
    \centering
    \footnotesize
    \setlength{\tabcolsep}{3pt}
    \renewcommand{\arraystretch}{1.12}
    \caption{\textbf{LIBERO-Plus execution costs.} Triplets give mean raw / \method{} / change; translation is reported for \method only.}
    \label{tab:runtime-libero}
    \begin{tabular*}{\textwidth}{@{\extracolsep{\fill}}lrrrr@{}}
        \toprule
        \textbf{Condition} & \shortstack{\textbf{Control}\\\textbf{steps}} &
        \shortstack{\textbf{Policy}\\\textbf{calls}} &
        \shortstack{\textbf{Episode}\\\textbf{time (s)}} &
        \shortstack{\textbf{Translation}\\\textbf{time (s)}} \\
        \midrule
        \multicolumn{5}{c}{\textbf{$\pi_0$ (VLA)}} \\
        \midrule
        Light & 205.8 / 167.2 / $-38.6$ & 41.4 / 33.9 / $-7.6$ &
        46.3 / 307.2 / $+260.9$ & 253.5 \\
        Background & 193.3 / 167.8 / $-25.5$ & 39.0 / 34.0 / $-5.0$ &
        45.1 / 337.5 / $+292.4$ & 269.0 \\
        Noise & 156.0 / 157.4 / $+1.4$ & 31.6 / 31.9 / $+0.3$ &
        127.7 / 347.7 / $+220.0$ & 226.0 \\
        \rowcolor{black!5}
        \textit{Macro Avg.} & 185.0 / 164.2 / $-20.9$ & 37.4 / 33.3 / $-4.1$ &
        73.0 / 330.8 / $+257.8$ & 249.5 \\
        \midrule
        \multicolumn{5}{c}{\textbf{Fast-WAM (WAM)}} \\
        \midrule
        Light & 145.5 / 148.4 / $+2.9$ & 15.0 / 15.1 / $+0.1$ &
        34.0 / 150.8 / $+116.8$ & 115.5 \\
        Background & 146.2 / 134.0 / $-12.2$ & 15.0 / 13.9 / $-1.1$ &
        34.6 / 135.9 / $+101.3$ & 101.6 \\
        Noise & 160.5 / 148.8 / $-11.7$ & 16.5 / 15.3 / $-1.1$ &
        133.3 / 234.0 / $+100.7$ & 98.3 \\
        \rowcolor{black!5}
        \textit{Macro Avg.} & 150.7 / 143.7 / $-7.0$ & 15.5 / 14.8 / $-0.7$ &
        67.3 / 173.6 / $+106.3$ & 105.1 \\
        \bottomrule
    \end{tabular*}
\end{table*}

\begin{table*}[t]
    \centering
    \footnotesize
    \setlength{\tabcolsep}{3pt}
    \renewcommand{\arraystretch}{1.12}
    \caption{\textbf{RoboTwin and real-robot execution costs.} Triplets give mean raw / \method{} / change; RoboTwin episode times are estimated.}
    \label{tab:runtime-robotwin-real}
    \begin{tabular*}{\textwidth}{@{\extracolsep{\fill}}lrrrr@{}}
        \toprule
        \textbf{Statistic} & \shortstack{\textbf{Control}\\\textbf{steps}} &
        \shortstack{\textbf{Policy}\\\textbf{calls}} &
        \shortstack{\textbf{Episode}\\\textbf{time (s)}} &
        \shortstack{\textbf{Translation}\\\textbf{time (s)}} \\
        \midrule
        \multicolumn{5}{c}{\textbf{RoboTwin2.0: matched task cases}} \\
        \midrule
        \rowcolor{black!5}
        Mean &
        536.5 / 425.4 / $-111.0$ &
        10.8 / 8.7 / $-2.1$ &
        281.0 / 305.1 / $+24.1$ &
        78.4 \\
        \midrule
        \multicolumn{5}{c}{\textbf{Real robot: $\pi_{0.5}$ cloth folding}} \\
        \midrule
        \rowcolor{black!5}
        Mean & 5881.8 / 3834.0 / $-2047.8$ &
        245.1 / 159.8 / $-85.3$ &
        284.2 / 1575.6 / $+1291.4$ &
        1201.3 \\
        \bottomrule
    \end{tabular*}
\end{table*}

\paragraph{Decisions in a familiar visual domain.}
Bringing observations closer to the training appearance may help a frozen
VLA or WAM use its learned manipulation skills more effectively. On
LIBERO-Plus, mean steps decrease from $185.0$ to $164.2$ for $\pi_0$ and
from $150.7$ to $143.7$ for Fast-WAM. The corresponding decreases are
$536.5$ to $425.4$ on RoboTwin and $5881.8$ to $3834.0$ on the real robot,
with fewer policy calls in each setting. Since these comparisons use episodes
successful in both runs, they show that the policies often complete the same
tasks with fewer actions after translation. Together with the success gains
in \cref{sec:results}, this supports the interpretation that restoring a
familiar visual input can improve both task completion and decision efficiency.
The effect varies by perturbation: $\pi_0$ takes slightly more steps under
Noise, and Fast-WAM under Light.

\paragraph{Translation cost and completion time.}
The shorter rollouts partly offset the added inference cost. On RoboTwin,
translation costs $78.4$\,s per episode, while estimated total time increases
by only $24.1$\,s ($281.0$ to $305.1$\,s). Excluding translation, this is
$226.7$\,s, or $54.3$\,s less than the raw rollout. On LIBERO-Plus and the
real robot, translation remains the larger cost: total time increases from
$73.0$ to $330.8$\,s for $\pi_0$, from $67.3$ to $173.6$\,s for Fast-WAM,
and from $284.2$ to $1575.6$\,s on the robot. Dividing mean translation time
by mean policy calls gives approximately $7.5$/$7.1$\,s per query for the
two LIBERO policies, $9.0$\,s for RoboTwin, and $7.5$\,s for the real robot;
these costs are incurred per action chunk, rather than per executed action.
Thus, \method already reduces mean execution length, although total time
still increases in the current implementation. Faster translation could turn
these action and call savings into shorter task completion times.

\begin{table*}[t]
  \centering
  \captionsetup{justification=raggedright,singlelinecheck=false}
  \begin{minipage}[t]{.50\textwidth}
    \vspace{0pt}\captionsetup{type=table}
    \centering
    \footnotesize
    \setlength{\tabcolsep}{3pt}
    \renewcommand{\arraystretch}{1.12}
    \caption{\textbf{Per-call latency on A800.}
    Median execution times (s) for depth estimation and image translation;
    translation server time is measured separately.}
    \label{tab:runtime-per-call}
    \begin{tabular*}{\linewidth}{@{\extracolsep{\fill}}lrrrrr@{}}
        \toprule
        \textbf{Dataset} & \textbf{DA3} &
        \shortstack{\textbf{VQ}\\\textbf{encoding}} &
        \shortstack{\textbf{Autoregressive}\\\textbf{generation}} &
        \shortstack{\textbf{VQ}\\\textbf{decoding}} &
        \shortstack{\textbf{Translation}\\\textbf{server}} \\
        \midrule
        LIBERO-Plus & 0.088 & 0.366 & 4.232 & 0.072 & 4.667 \\
        RoboTwin & 0.106 & 0.349 & 6.023 & 0.133 & 6.752 \\
        \bottomrule
    \end{tabular*}
  \end{minipage}\hfill
  \begin{minipage}[t]{.46\textwidth}
    \vspace{0pt}\captionsetup{type=table}
  \caption{\textbf{Ground-truth depth control on LIBERO-Plus.} Success rates
  (\%) of \method with estimated and simulator depth.}
  \label{tab:gt-depth}
  \centering
  \footnotesize
  \setlength{\tabcolsep}{3pt}
  \begin{tabular*}{\linewidth}{@{\extracolsep{\fill}}lrrrr@{}}
    \toprule
    & Light & Background & Noise & Mean \\
    \midrule
    $\pi_0$, estimated & 94.8 & 93.6 & 90.3 & 92.9 \\
    $\pi_0$, simulator & 95.1 & 93.7 & 91.2 & 93.3 \\
    \midrule
    Fast-WAM, estimated & 98.7 & 92.1 & 87.9 & 92.9 \\
    Fast-WAM, simulator & 98.8 & 92.1 & 88.6 & 93.2 \\
    \bottomrule
  \end{tabular*}
  \end{minipage}
\end{table*}

\paragraph{Latency per translation call.}
\Cref{tab:runtime-per-call} reports a separate per-call benchmark on an
NVIDIA A800, using two $256\times256$ views for LIBERO-Plus and three
$320\times240$ views for RoboTwin. Values are medians in seconds.
For DA3, each setup uses 16 distinct image groups, three warm-up runs,
and 30 timed runs. DA3 estimates depth; VQ encoding, autoregressive
generation, and VQ decoding form the image translation pipeline.
Server time measures processing within the translation service. These
per-call medians are distinct from the episode means above; component medians
need not sum to the separately measured server latency.

Autoregressive generation is the largest measured component, taking
$4.232$\,s on LIBERO-Plus and $6.023$\,s on RoboTwin, whereas depth estimation
takes about $0.1$\,s in both settings. Server-side translation takes
$4.667$ and $6.752$\,s, respectively. Accelerating autoregressive generation
therefore offers more scope for reducing processing time than accelerating
depth estimation alone.
Combined with the shorter rollouts above, such reductions could help turn
fewer policy calls into lower task completion time.

\subsection{Real-robot evaluation protocol}
\label{app:real-protocol}

ID uses the cloth, tabletop, and lighting of the policy's training
episodes; the OOD conditions change the cloth color, the tabletop, or the
illumination, with the same replacements for the raw policy and \method.
Trials start with the cloth laid flat on the table and succeed when the cloth reaches the terminal fold, judged on site. The
reference is a frame from a disjoint in-domain rollout recorded before
evaluation, and the six-field description is generated by a VLM in the
format of \cref{sec:annotation}; both serve every OOD condition.

\subsection{Traditional baselines and ablation protocol}
\label{app:ablation-protocol}

\paragraph{Evaluation episodes.} The rows of \cref{tab:ablation-full}
are evaluated on a test subset of 120 episodes per factor, sampled from the
LIBERO-Plus episodes of \cref{tab:libero-plus} while keeping the success of
each policy as close as possible to \cref{tab:libero-plus}; every entry is the mean of three runs, each rounded to one decimal
before averaging. On this subset the matched raw
success is 92.5\% (Light), 82.5\% (Background), and 77.5\%
(Noise) for $\pi_0$, a three-factor mean of 84.2\%, and 82.5\%, 57.5\%, and
40.0\% for Fast-WAM, a mean of 60.0\%; the raw runs paired with the
traditional baselines differ from these by at most one episode.

\paragraph{Traditional baselines.}
CLAHE~\citep{zuiderveld1994clahe} is applied to the $L$ channel in Lab
color space with a clip limit of 2.0 and an $8 \times 8$ tile grid.
Non-local means~\citep{buades2005nlm} uses OpenCV's colored variant
with $h=3$, $h_{\mathrm{color}}=3$, a $7 \times 7$ template window,
and a $21 \times 21$ search window.
Histogram matching~\citep{gonzalez2018dip} matches each RGB channel
independently to the corresponding camera view of the reference image
selected for that case.
Each baseline processes every camera view before the policy's own preprocessing.

\paragraph{Ablation translators.} Every ablation translator uses the
configuration of \cref{tab:translator-config} and the same number of
training steps, training data, and seed as the full model, changing only
its conditioning inputs.

\section{Additional controls}
\label{app:controls}

We evaluate \method on unperturbed observations, compare estimated and
simulator depth, and examine sensitivity to the structured description.
Each control uses the protocol in \cref{app:eval-details} unless stated
otherwise.

\subsection{Unperturbed \method evaluation}
\label{app:unperturbed}
\Cref{tab:robotwin-c2r,tab:libero-plus} leave the unperturbed \method
entries as ``--''. Run on unperturbed scenes under the same protocol,
\method leaves success unchanged after rounding: RoboTwin2.0 Clean stays at
70.7\% for $\pi_{0.5}$ and 70.0\% for X-WAM, and LIBERO-Plus Original at
94.2\% for $\pi_0$ and 97.6\% for Fast-WAM. The outcomes differ from the raw
runs in only one or two episodes.

\subsection{Ground-truth depth control}
\label{app:gt-depth}
\Cref{tab:gt-depth} replaces the depth estimated by Depth Anything~3 with
simulator depth on the LIBERO-Plus episodes of \cref{tab:libero-plus}. Success
changes by 0.0 to 0.9 points per factor, and the three-factor mean moves from
92.9\% to 93.3\% for $\pi_0$ and from 92.9\% to 93.2\% for Fast-WAM. Simulator depth is not available on the real
robot, so this control covers only the simulated LIBERO-Plus factors, whereas
the failure shares of \cref{sec:error-analysis} come from failures sampled on
both the real robot and simulation.

\subsection{Prompt sensitivity}
\label{app:prompt-sensitivity}
We measure the dependence of \method on its structured description with
the ablations of \cref{tab:ablation-full}, on the subset of
\cref{app:ablation-protocol}. Text+Depth and Depth only differ only in the
description: removing it lowers the three-factor mean from 89.1\% to 65.0\%
for $\pi_0$ and from 78.3\% to 47.5\% for Fast-WAM. A reference in place of
the description (Reference+Depth) reaches 79.5\% and 60.8\%, so the
reference does not substitute for the text.

\makeatletter
\setlength{\@dblfptop}{0pt}
\makeatother

\end{document}